%% file: main.tex
\documentclass[10pt,twocolumn,letterpaper]{article}

\usepackage[pagenumbers]{cvpr}
\input{preamble}
\usepackage{balance}

\definecolor{cvprblue}{rgb}{0.21,0.49,0.74}
\usepackage[pagebackref,breaklinks,colorlinks,allcolors=cvprblue]{hyperref}

\hypersetup{
  pdftitle={Raster-200k: Exposing and Bridging the Modality Gap in Visually-Rendered Question Answering},
  pdfauthor={Linyi Li; Zhenyuan Chen; Zitang Wang; Ming-Ming Cheng; Xiang Li},
  pdfsubject={Computer Vision and Pattern Recognition (cs.CV)},
  pdfkeywords={Raster-200k, visually-rendered question answering, multimodal large language models, MP-OPD}
}

\def\confName{CVPR}
\def\confYear{2027}

\title{Raster-200k: Exposing and Bridging the Modality Gap\\in Visually-Rendered Question Answering}
\author{%
Linyi Li$^{1}$ \quad Zhenyuan Chen$^{1}$\thanks{Corresponding authors.} \quad Zitang Wang$^{4}$ \quad Ming-Ming Cheng$^{2,1}$ \quad Xiang Li$^{2,1,3}$\textsuperscript{*} \\[2pt]
{\fontsize{9.5}{11}\selectfont $^{1}$VCIP, College of Computer Science, Nankai University, China\hspace{1.1em}$^{2}$NKIARI, Shenzhen Futian, Nankai University, China} \\
{\fontsize{9.5}{11}\selectfont $^{3}$AAIS, Nankai University, China\hspace{1.1em}$^{4}$The University of Hong Kong, Hong Kong, China} \\
{\fontsize{9}{11}\selectfont \href{mailto:lilinyi@mail.nankai.edu.cn}{\color{black}\texttt{lilinyi@mail.nankai.edu.cn}}\texttt{;}\hspace{0.4em}\href{mailto:zhenyuanchen@mail.nankai.edu.cn}{\color{black}\texttt{zhenyuanchen@mail.nankai.edu.cn}}\texttt{;}\hspace{0.4em}\href{mailto:xiang.li.implus@nankai.edu.cn}{\color{black}\texttt{xiang.li.implus@nankai.edu.cn}}}
}

\begin{document}
\makeatletter
\patchcmd{\@maketitle}{\vspace*{24pt}}{\vspace*{9pt}}{}{}
\patchcmd{\@maketitle}{\vspace*{12pt}}{\vspace*{0pt}}{}{}
\patchcmd{\@maketitle}{\vskip .375in}{\vskip 0.10in}{}{}
\patchcmd{\@maketitle}{\begin{tabular}[t]{c}}{\renewcommand{\arraystretch}{0.85}\begin{tabular}[t]{@{}c@{}}}{}{}
\g@addto@macro\@maketitle{%
  \noindent\begin{minipage}{\textwidth}
    \input{figures/samples/dataset_samples}
  \end{minipage}\par\vspace{6pt}%
}
\makeatother
\maketitle

\input{sections/00_abstract}
\input{sections/01_introduction}
\input{sections/02_related_work}
\input{sections/03_benchmark}

\input{sections/05_method}
\input{sections/04_benchmark_results}

\input{sections/06_experiments}
\input{sections/09_conclusion}

\clearpage
\nobalance
\input{sections/acknowledgments}
\input{sections/llm_usage_statement}

{\small\setlength{\baselineskip}{10.1pt}

}

\input{sections/supplementary_setup}
\input{sections/10_appendix}
\end{document}

%% file: preamble.tex
\PassOptionsToPackage{no-math}{fontspec}
\usepackage[UTF8,scheme=plain,fontset=fandol]{ctex}
\usepackage[T1]{fontenc}
\IfFontExistsTF{texgyreheros-regular.otf}{%
  \newfontfamily\paperfigurefont{texgyreheros-regular.otf}%
}{%
  \newcommand{\paperfigurefont}{\sffamily}%
}

\usepackage{amsmath,amssymb,mathtools}
\usepackage{metalogo}
\usepackage{booktabs}
\usepackage{multirow}
\usepackage{makecell}
\usepackage{array}
\usepackage{tabularx}
\usepackage{graphicx}
\usepackage{float}
\usepackage{afterpage}
\usepackage{needspace}
\usepackage{xcolor}
\usepackage{colortbl}
\usepackage{microtype}
\DeclareMicrotypeSet{cvprtext}{encoding={OT1,T1,TU}}
\UseMicrotypeSet[protrusion]{cvprtext}
\usepackage{enumitem}
\usepackage{siunitx}
\usepackage{tikz}
\usepackage{pgfplots}
\usepackage{xspace}

\usetikzlibrary{arrows.meta,positioning,fit,calc,backgrounds}
\definecolor{flowink}{HTML}{24354B}
\definecolor{flowmuted}{HTML}{64748B}
\definecolor{flowline}{HTML}{D7DFE9}
\definecolor{flowblue}{HTML}{356AA5}
\definecolor{flowteal}{HTML}{208579}
\definecolor{flowamber}{HTML}{B87B22}
\definecolor{flowpurple}{HTML}{7961A8}
\tikzset{
  flow arrow/.style={-{Latex[length=2mm,width=1.4mm]},line width=.8pt,draw=flowmuted},
  flow feedback/.style={flow arrow,dashed,draw=flowamber},
  flow panel/.style={rounded corners=3mm,line width=.6pt,draw=flowline,fill=white},
  flow card/.style={rounded corners=1.8mm,line width=.65pt,draw=flowline,
    fill=white,align=center,inner sep=2mm,font=\sffamily\small,text=flowink},
  flow heading/.style={font=\sffamily\small\bfseries,text=flowink},
  flow note/.style={font=\sffamily\scriptsize,text=flowmuted,align=center},
  flow badge/.style={rounded corners=1mm,inner xsep=2mm,inner ysep=1mm,
    font=\sffamily\scriptsize\bfseries,text=white}
}
\pgfplotsset{compat=1.18}
\newcommand{\benchmark}{Raster-200k\xspace}
\newcommand{\methodname}{MP-OPD\xspace}
\newcommand{\methodfullname}{Modality-Privileged On-Policy Distillation\xspace}
\newcommand{\rastersubset}[1]{\mbox{Raster-200k-#1}}
\newcommand{\rasternamingnote}{Subset abbreviations are defined in Appendix~\ref{app:splits}; compact labels omit the Raster-200k- prefix. }
\newcommand{\singlequestion}{\textit{single-question}\xspace}
\newcommand{\multiquestion}{\textit{multi-question}\xspace}
\newcommand{\blankcell}{\phantom{00.00}}

\newcolumntype{Y}{>{\centering\arraybackslash}X}
\newcolumntype{L}[1]{>{\raggedright\arraybackslash}p{#1}}
\newcolumntype{C}[1]{>{\centering\arraybackslash}p{#1}}

\setlist[itemize]{leftmargin=*,nosep}
\setlist[enumerate]{leftmargin=*,nosep}
\renewcommand{\arraystretch}{1.08}

\AtBeginEnvironment{abstract}{\setlength{\parskip}{0pt}}

\AddToHook{begindocument/end}{%
  \crefname{figure}{Fig.}{Figs.}%
  \Crefname{figure}{Fig.}{Figs.}%
  \crefname{table}{Tab.}{Tabs.}%
  \Crefname{table}{Tab.}{Tabs.}%
  \crefname{equation}{Eq.}{Eqs.}%
  \Crefname{equation}{Eq.}{Eqs.}%
}

%% file: figures/samples/dataset_samples.tex
\centering
\includegraphics[width=\textwidth]{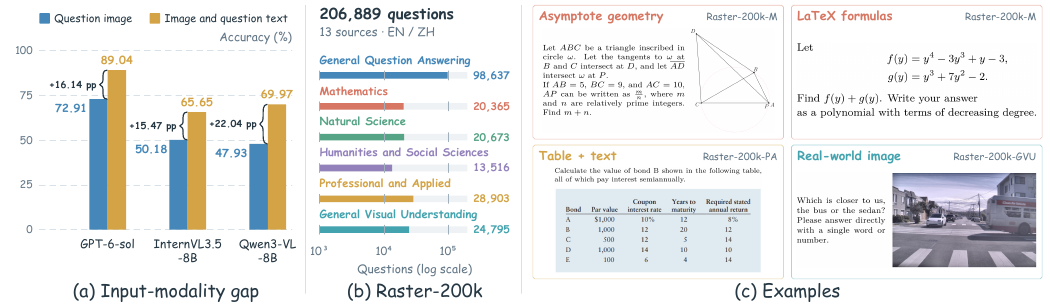}
\captionof{figure}{\textbf{Overview of Raster-200k.} (a) Paired overall accuracy when models receive question images alone or with the question text. (b) Question counts across six capability categories on a logarithmic axis. (c) Four English examples containing diagrams, formulas, tables, and real-world imagery.}
\label{fig:dataset-samples}
\label{fig:dataset-composition}
\label{fig:modality-comparison}

%% file: sections/00_abstract.tex
\begin{abstract}\setlength{\baselineskip}{11.5pt} 
Questions in screenshots, documents, and examination pages require multimodal large language models (MLLMs) to read visual text, locate evidence, and reason over shared visual content. We introduce \benchmark, a Chinese--English visually-rendered question-answering benchmark comprising 206,889 question records across six capabilities, for paired evaluation across languages, domains, and page layouts. Its pages combine text, formulas, diagrams, tables, and native images, supporting paired comparisons of question-text access and \singlequestion{} versus \multiquestion{} layouts. Across thirteen proprietary and open-weight models, overall accuracy ranges from 28.05\% to 87.46\%. Providing the question text alongside the image improves accuracy by more than 15 percentage points across three representative models spanning distinct families and scales, while page-layout effects vary by task. We propose \methodfullname (MP-OPD) to bridge this gap without answer labels. The student first processes question images through recurrent latent tokens; a frozen, text-privileged teacher supplies token-level reverse-KL supervision along student-generated prefixes. MP-OPD improves overall accuracy over the base model by 10.12 percentage points. The dataset is available on \href{https://huggingface.co/datasets/CNhow/Raster-200k}{Hugging~Face} and the code on \href{https://github.com/HonokaLLY/MP-OPD}{GitHub}.\par
\end{abstract}

%% file: sections/01_introduction.tex
\section{Introduction}
\label{sec:introduction}

Questions in documents, screenshots, and examination pages are naturally presented through a combination of text, formulas, tables, and figures. Answering them is an important application of multimodal large language models (MLLMs), spanning document understanding~\cite{mathew2021docvqa}, chart interpretation~\cite{masry2022chartqa}, and academic problem solving~\cite{yue2024mmmu}. Direct image input aligns with how people naturally view such content and preserves the shared visual context, including the spatial relationships between a question and its supporting evidence, while also offering reduced input-token costs~\cite{vansprang2026rest} and shorter responses~\cite{choi2026ippg} under suitable visual-input conditions. Realizing these benefits, however, requires models to connect visual reading with problem solving: even on \multiquestion pages, they must isolate the target question, identify relevant evidence, and reason over it. Evaluating how well current models achieve this integration is therefore central to visually-rendered question answering.

Existing benchmarks address different facets of this problem, yet none isolates the full interplay between visual reading, subject reasoning, and page layout. TextVQA~\cite{singh2019textvqa}, DocVQA~\cite{mathew2021docvqa}, and ChartQA~\cite{masry2022chartqa} target scene text, documents, and charts, offering specialized visual-reading settings with limited coverage of broader disciplinary knowledge. Conversely, MMMU~\cite{yue2024mmmu}, MMBench~\cite{liu2024mmbench}, and MathVision~\cite{wang2024mathvision} evaluate broad subject knowledge and visual reasoning, but they do not isolate visual question reading by treating question-text access and page layout as controlled variables. Closer to our setting, PixelWorld~\cite{lyu2025pixelworld}, REST+~\cite{vansprang2026rest}, and Reading, Not Thinking~\cite{sun2026readingnotthinking} render tasks into pixel space to study rendering consistency and modality gaps. However, these benchmarks remain limited to English and diverge in subject scope and input design, without jointly pairing modality-access controls with \singlequestion and \multiquestion layouts. A unified bilingual evaluation spanning these domains while systematically pairing text-access conditions with page layouts is therefore needed to study how models read and solve visually presented questions.

\input{figures/pipeline/benchmark_pipeline}

To enable this systematic study, we introduce Raster-200k, a Chinese--English visually-rendered question-answering benchmark comprising 206,889 records curated from 13 public sources across six capability categories. Our rendering pipeline compiles stems, multiple-choice options, mathematical formulas, code-generated diagrams, and native images into unified pages while retaining source question text and gold answers. For sources supporting both layouts, we render \singlequestion pages and \multiquestion pages containing several items, pairing each page with a shared answering instruction that specifies the target question when needed. Both layouts preserve exact item identities and ground-truth answers for controlled comparison. Fig.~\ref{fig:dataset-samples} illustrates the corpus distribution and representative pages, and Fig.~\ref{fig:benchmark-pipeline}(a) details the rendering pipeline.

Evaluating thirteen proprietary and open-weight models on Raster-200k exposes a wide performance gap, with overall accuracy spanning 28.05\% to 87.46\%. For three representative models across distinct families and scales, namely GPT-6-sol~\cite{openai2026gpt6sol}, InternVL3.5-8B~\cite{wang2025internvl35}, and Qwen3-VL-8B~\cite{bai2025qwen3vl}, providing source question text alongside the image boosts accuracy by over 15 percentage points (Fig.~\ref{fig:dataset-samples}(a)). This gap shows that models underutilize their existing knowledge and reasoning capabilities when forced to read questions directly from pixels. Page layout compounds this challenge: across 44,369 paired questions, shifting from \singlequestion to \multiquestion pages drops accuracy from 47.80\% to 27.65\% for Qwen3-VL-8B and from 50.23\% to 23.95\% for InternVL3.5-8B. These findings underscore the urgency of tightly coupling visual question reading with problem solving across input modalities and layouts.

To bridge this modality gap, we introduce Modality-Privileged On-Policy Distillation (MP-OPD), a label-free adaptation framework that exploits source question text as privileged information~\cite{vapnik2009lupi} during training. Specifically, the student first encodes the question image through recurrent latent tokens to integrate visual information before sampling discrete answer trajectories. A frozen copy of the same backbone, augmented with the source question text in addition to the shared image and instruction, serves as a text-privileged teacher that supplies token-level reverse-KL supervision along the student's answer prefixes. At inference, the LoRA-adapted student~\cite{hu2022lora} operates solely on question images, requiring neither the teacher nor source text.


Our contributions are threefold:
\begin{itemize}
  \item \textbf{Raster-200k.} We construct a bilingual benchmark comprising 206,889 visually-rendered questions from 13 sources across six capability categories, supporting paired evaluations of question-text access and \singlequestion versus \multiquestion layouts.
  \item \textbf{Evaluation.} We benchmark thirteen MLLMs, exposing modality gaps above 15 percentage points and substantial degradation on \multiquestion pages, which underscores the challenge of coupling visual question reading with reasoning.
  \item \textbf{MP-OPD.} We introduce an on-policy distillation framework pairing recurrent latent tokens with reverse-KL feedback from a text-privileged teacher on student-generated prefixes, enabling label-free LoRA adaptation that boosts overall accuracy by 10.12 percentage points.
\end{itemize}

%% file: figures/pipeline/benchmark_pipeline.tex
\begin{figure*}[t]
  \centering
  \edef\rasterpanelheight{\the\dimexpr .288\textwidth\relax}
  \begin{minipage}[b]{.605\textwidth}
    \centering
    \begin{minipage}[c][\rasterpanelheight][c]{\linewidth}
      \includegraphics[width=\linewidth]{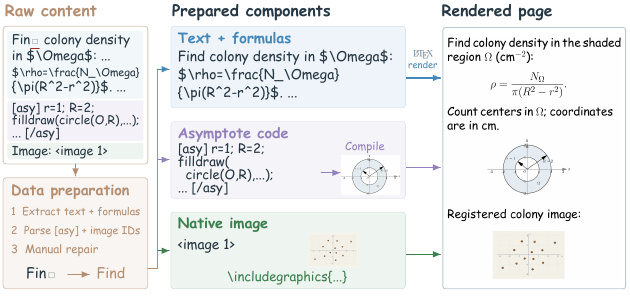}
    \end{minipage}\par\vspace{3pt}
    {\paperfigurefont\fontsize{8.5}{10}\selectfont\mdseries (a) Data preparation and rendering\par}
  \end{minipage}\hfill
  \begin{minipage}[b]{.002\textwidth}
    {\color[HTML]{D8E1E7}\rule{.35pt}{\rasterpanelheight}}\par
    \vspace{3pt}\mbox{\rule{0pt}{10pt}}\par
  \end{minipage}\hfill
  \begin{minipage}[b]{.38\textwidth}
    \centering
    \begin{minipage}[c][\rasterpanelheight][c]{\linewidth}
      \vspace*{12pt}
      \input{tables/benchmark_comparison}
    \end{minipage}\par\vspace{3pt}
    {\paperfigurefont\fontsize{8.5}{10}\selectfont\mdseries (b) Benchmark comparison\par}
  \end{minipage}
  \caption{\textbf{Dataset construction and coverage.} (a) An example of data preparation and rendering process. (b) Benchmark sizes and documented coverage. Q (k) follows source split scopes and includes adaptation records for Raster-200k; ZH/EN denote task language, and a dash denotes coverage not established under our six-category mapping.}
  \label{fig:benchmark-pipeline}
  \label{fig:benchmark-comparison}
\end{figure*}

%% file: tables/benchmark_comparison.tex
{
  \fontsize{6.7}{8.6}\selectfont
  \renewcommand{\arraystretch}{1.23}
  \setlength{\tabcolsep}{0.65pt}
  \begin{tabular*}{\linewidth}{@{\extracolsep{\fill}}lrrcccccccc@{}}
    \toprule
    & & & \multicolumn{2}{c}{Language} & \multicolumn{6}{c}{Capability} \\
    \cmidrule(lr){4-5}\cmidrule(lr){6-11}
    Benchmark & Src. & Q (k) & ZH & EN & GQA & M & NS & HSS & PA & GVU \\
    \midrule
    TextVQA~\cite{singh2019textvqa} & 1 & 45.3 & -- & $\checkmark$ & -- & -- & -- & -- & -- & $\checkmark$ \\
    DocVQA~\cite{mathew2021docvqa} & 1 & 50.0 & -- & $\checkmark$ & -- & -- & -- & -- & -- & -- \\
    ChartQA~\cite{masry2022chartqa} & 1 & 32.7 & -- & $\checkmark$ & -- & $\checkmark$ & -- & -- & -- & $\checkmark$ \\
    \midrule
    REST+~\cite{vansprang2026rest} & 1 & 1.1 & -- & $\checkmark$ & $\checkmark$ & $\checkmark$ & $\checkmark$ & $\checkmark$ & $\checkmark$ & -- \\
    \makecell[l]{Reading, Not\\ Thinking}~\cite{sun2026readingnotthinking} & 7 & 18.4 & -- & $\checkmark$ & $\checkmark$ & $\checkmark$ & $\checkmark$ & $\checkmark$ & $\checkmark$ & -- \\
    PixelWorld~\cite{lyu2025pixelworld} & 11 & 105.4 & -- & $\checkmark$ & $\checkmark$ & $\checkmark$ & $\checkmark$ & $\checkmark$ & $\checkmark$ & $\checkmark$ \\
    \textbf{\benchmark} & \textbf{13} & \textbf{206.9} & $\checkmark$ & $\checkmark$ & $\checkmark$ & $\checkmark$ & $\checkmark$ & $\checkmark$ & $\checkmark$ & $\checkmark$ \\

    \bottomrule
  \end{tabular*}
}

%% file: sections/02_related_work.tex
\section{Related Work}
\label{sec:background}
\label{sec:related-work}

\paragraph{Visually-Rendered Benchmarks.}
TextVQA~\cite{singh2019textvqa}, DocVQA~\cite{mathew2021docvqa}, and ChartQA~\cite{masry2022chartqa} study reading and answering over scene text, documents, and charts; MMMU~\cite{yue2024mmmu}, MMBench~\cite{liu2024mmbench}, and MathVision~\cite{wang2024mathvision} extend evaluation to disciplinary knowledge and visual reasoning. PIXEL~\cite{rust2023pixel}, Pix2Struct~\cite{lee2023pix2struct}, and Donut~\cite{kim2022donut} develop pixel-based representations and OCR-free processing. PixelWorld~\cite{lyu2025pixelworld} unifies language, tables, mathematics, and diagrams in pixel space, while REST+~\cite{vansprang2026rest} examines consistency under modality and rendering changes. \benchmark brings Chinese and English source questions into a shared subject-aware taxonomy and combines formulas, code-generated diagrams, and native images with paired \singlequestion{} and \multiquestion{} page evaluation.

\paragraph{Distillation with Privileged Information.}
Privileged-information learning uses information available only during training to improve predictions from the inputs available at inference~\cite{vapnik2009lupi}. For visually presented text, the corresponding source text provides a natural privileged view. Reading, Not Thinking~\cite{sun2026readingnotthinking} adapts models that answer questions from images using correct reasoning traces generated by the same model from text inputs. SPIRAL-OPD~\cite{liang2026spiral} instead aligns rendered-image and native-text paths through token-level supervision on student-generated answer prefixes. Its task query remains in text, while the long context is rendered into images. Both works report transfer to unseen benchmarks, but joint generalization across languages, native visual content, and question-page layouts remains less explored. This broader setting calls for connecting visual question reading with problem solving across diverse input formats. \methodname addresses this setting by retaining the question image in both teacher and student inputs and providing source question text only to the teacher. Its gains extend beyond the training domains, improving the coordination of visual reading and problem solving across heterogeneous question pages.

\paragraph{On-Policy Distillation and Latent CoT.}
On-policy distillation trains on trajectories generated by the current student, allowing the teacher to supervise the answer histories encountered during generation. MiniLLM~\cite{gu2024minillm} combines reverse-KL distillation with on-policy optimization, while GKD~\cite{agarwal2024gkd} studies distillation from self-generated sequences. Continuous latent reasoning introduces intermediate computation through hidden states: Coconut~\cite{hao2025coconut} feeds continuous thoughts back into the model, and CODI~\cite{shen2025codi} distills explicit reasoning into continuous states. These approaches provide the foundations for combining student-generated trajectories with recurrent latent computation. In \methodname, latent tokens precede answer generation, and the text-privileged teacher supplies token-level feedback along the student's answer trajectory, connecting latent question processing with subsequent reasoning.

%% file: sections/03_benchmark.tex
\section{Dataset}
\label{sec:method-dataset}
\label{sec:dataset}

\input{figures/method/latent_opd}

We construct \benchmark to provide a unified question-page representation for evaluating visual question reading and answering. The dataset comprises 206,889 question records from 13 sources, organized into six capability categories.

\subsection{Data Curation Process}

\paragraph{Data collection and categorization.}
Existing question-answering datasets offer extensive subject coverage and established answer annotations. We collect question records from 13 publicly available text-based and multimodal datasets: AIME 2024~\cite{maxwelljia2024aime}, C-Eval~\cite{huang2023ceval}, Chinese-SimpleQA~\cite{he2024chinese}, GPQA-Diamond~\cite{rein2023gpqa}, MATH~\cite{hendrycks2021math}, MMBench~\cite{liu2024mmbench}, MMLU~\cite{hendrycks2021mmlu}, MMLU-Pro~\cite{wang2024mmlupro}, MMLU-Redux 2.0~\cite{gema2025mmluredux}, MMMU~\cite{yue2024mmmu}, MathVision~\cite{wang2024mathvision}, RealWorldQA~\cite{xai2024realworldqa}, and SimpleQA~\cite{wei2024simpleqa}. We retain their question content and answer annotations, standardize the question, answer, split, and subject fields across sources, and assign each question to one capability category based on its original subject or category label and task content. As shown in Fig.~\ref{fig:benchmark-comparison}(b), \benchmark covers all six capability categories and both Chinese and English. Detailed categorization rules and source-to-capability mappings are provided in Appendix~\ref{app:splits}.

\paragraph{Content extraction and normalization.}
To render the source content as question images, we extract question text, answer options, formulas, Asymptote drawing code, and associated images while preserving question order, option indices, and references between text and images. We retain the original \LaTeX{} structure of mathematical expressions, normalize special characters and line breaks, and restore missing mathematical environments for consistent typesetting. Corrupted characters are manually corrected using the question context. Fig.~\ref{fig:benchmark-pipeline}(a) illustrates this process with a question combining text, formulas, an Asymptote diagram, and a native image.

\paragraph{Image rendering.}
We select the rendering pipeline according to the typesetting requirements of the normalized content. Questions containing formulas or Asymptote code are typeset in \LaTeX{}. Asymptote code is first compiled into diagrams, which are inserted alongside native images at the positions referenced in the question text. The assembled content is then rendered using a \LaTeX{} engine; detailed settings are provided in Appendix~\ref{app:rendering-config}. Plain-text questions are rendered using Python PIL for font measurement, line wrapping, and text drawing. \textit{Multi-question} inputs group numbered questions from the same source; the page template and rasterization settings are specified in Appendix~\ref{app:rendering-config}.

%% file: figures/method/latent_opd.tex
\begin{figure*}[t]
  \centering
  \includegraphics[width=.94\textwidth]{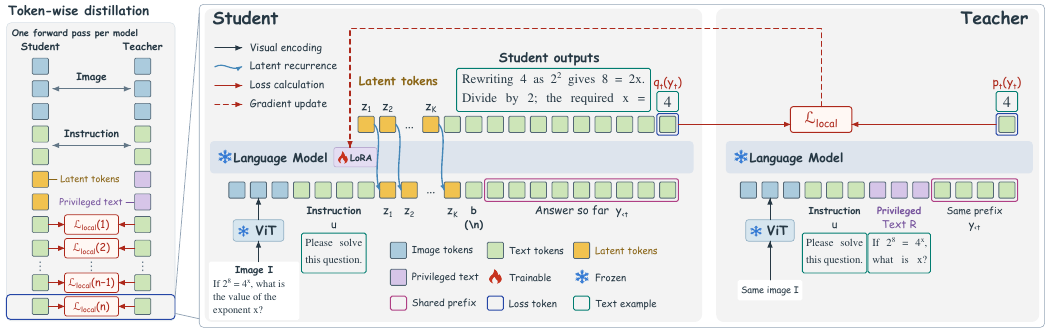}\par\vspace{3pt}
  {\paperfigurefont\fontsize{8.5}{10}\selectfont\mdseries
    \noindent\makebox[\textwidth][l]{%
      \hspace{.03\textwidth}%
      \makebox[.21\textwidth][l]{(a) Token-wise supervision}%
      \hspace{.3468\textwidth}%
      \makebox[0pt][c]{(b) Final-token detail}%
    }\par}
  \caption{\textbf{Overview of \methodname.} (a) Given a sampled student answer, one full forward pass per model provides scores at all answer positions for computing the token-wise losses. The blue outline highlights the final-token loss, enlarged in (b). The student processes the question image through latent tokens, while a frozen teacher additionally receives the question text and scores the same answer prefix. The local reverse-KL loss $\mathcal L_{\mathrm{local}}$ updates the student's LoRA~\cite{hu2022lora} adapters. The symbols $u$, $b$, $R$, $y_{<t}$, $q_t$, and $p_t$ are defined in Sec.~\ref{sec:method}.}
  \label{fig:latent-opd}
\end{figure*}

%% file: sections/05_method.tex
\section{Method}
\label{sec:method}

To connect visual question reading with problem solving, we propose \methodfullname (\methodname). As illustrated in Fig.~\ref{fig:latent-opd}, a text-privileged teacher provides token-level supervision along answer trajectories generated by a student that receives question images, enabling adaptation without answer labels.

\subsection{Teacher and Student}

\paragraph{Modality-Privileged Teacher.}
The teacher receives the question text in addition to the image and instruction shared with the student. Formally, let $I$ denote a rendered question image, $u$ the shared instruction specifying the task and output format, and $R$ the source question text, options, and available hints. The student and teacher receive, respectively,
\begin{equation}
  x_S=(I,u), \qquad x_T=(I,u,R).
  \label{eq:modality-inputs}
\end{equation}
The text $R$ is available from the rendering source and serves as privileged information during training~\cite{vapnik2009lupi}. Retaining $I$ gives the teacher access to native images and compiled Asymptote diagrams that are absent from $R$. The additional text reduces the need to recognize question text and formulas from pixels while preserving the visual evidence needed to solve the question. The teacher is an independently frozen copy of the student's pretrained backbone.

\paragraph{Continuous Reading Student.}
When a question is presented as pixels, the model must read its text and connect information across spatial regions before answering. We introduce a continuous reading phase to provide computation for this integration before the first discrete answer token is generated. Following recurrent continuous-thought mechanisms~\cite{hao2025coconut,shen2025codi}, the student performs $K$ recurrent steps after encoding the image and instruction as $(h_0,C_0)=F_\phi(x_S)$. For $i=1,\ldots,K$,
\begin{equation}
  z_i=h_{i-1}, \qquad (h_i,C_i)=F_\phi(z_i;C_{i-1}).
  \label{eq:latent-recurrence}
\end{equation}
$F_\phi$ denotes the student backbone with trainable LoRA parameters $\phi$, $h_i$ is the final-layer hidden state at the last sequence position, and $C_i$ is the key-value (KV) cache; $h_0$ and $C_0$ are their initial values after encoding $x_S$. Each latent token $z_i$ is a continuous hidden state fed back directly as the next input embedding. The hidden state and input embedding have the same dimension, so this identity mapping introduces no additional parameters. Language-layer adapters process the recurrent latent tokens, while input-embedding and output-head adapters adapt the discrete input and output representations. Training these I/O adapters allows the discrete token representations to co-adapt with the recurrent hidden states, facilitating feature-space alignment when hidden states are fed back as input embeddings. Varying $K$ changes the amount of recurrent computation without changing the trainable parameter count.

The student then generates its answer from the image and the accumulated latent tokens. An ordinary newline token $b$ separates continuous reading from discrete answer generation, providing a textual boundary without adding a vocabulary item. We sample $y\sim\pi_\phi(\cdot\mid x_S,z_{1:K},b)$ from the autoregressive answer distribution
\begin{equation}
  \pi_\phi(y\mid x_S,z_{1:K},b)=\prod_{t=1}^{n}q_t(y_t).
  \label{eq:student-sampling}
\end{equation}
The sampled answer $y=(y_1,\ldots,y_n)$ has length $n$, with $t$ indexing answer positions. The sequence $z_{1:K}=(z_1,\ldots,z_K)$ contains the latent tokens, and $q_t$ is the student's next-token distribution defined below.

The teacher evaluates the student's own answer trajectory, providing feedback at the prefixes encountered during student generation. Specifically, both models condition on the same student-generated answer prefix for on-policy supervision~\cite{gu2024minillm,agarwal2024gkd}:
\begin{equation}
\begin{aligned}
  q_t(v)&=\pi_\phi(v\mid x_S,z_{1:K},b,y_{<t}),\\
  p_t(v)&=p_T(v\mid x_T,y_{<t}),\quad (v\in\mathcal V).
\end{aligned}
  \label{eq:opd-conditionals}
\end{equation}
Here, $y_{<t}=(y_1,\ldots,y_{t-1})$ is the student's answer prefix, $\mathcal V$ is the vocabulary, and $v$ is a candidate token. The distributions $q_t$ and $p_t$ are produced by the student $\pi_\phi$ and frozen teacher $p_T$, respectively. We pass the complete sampled answer $y$ to the teacher; a single causal forward pass yields $p_t(y_t)$ at every answer position. Gradients through $q_t(y_t)$ reach the student's latent tokens and adapter parameters.

\subsection{Training and Inference}

\paragraph{Training.}
Training aligns the student's next-token predictions with the text-privileged teacher on student-generated answer prefixes. At answer position $t$, we measure the token-level discrepancy using the reverse KL divergence $D_{\mathrm{RKL}}(q_t\|p_t)$ from the student distribution $q_t$ to the teacher distribution $p_t$:
\begin{equation}
D_{\mathrm{RKL}}(q_t\|p_t)
  =\sum_{v\in\mathcal V}q_t(v)\log\frac{q_t(v)}{p_t(v)}.
\label{eq:opd-token-loss}
\end{equation}
Here, $\mathcal V$ is the shared vocabulary. Evaluating this divergence over the full vocabulary incurs substantial memory and computation costs. Since $y_t\sim q_t(\cdot)$ is already sampled in the student's on-policy rollout $y$, we use a token-level policy-gradient surrogate with the prefix $y_{<t}$ held fixed:
\begin{equation}
\mathcal L_{\mathrm{local}}(t)
  =\operatorname{sg}\!\left(\log\frac{q_t(y_t)}{p_t(y_t)}\right)\log q_t(y_t).
\label{eq:opd-sampled-loss}
\end{equation}
The operator $\operatorname{sg}(\cdot)$ stops gradients through the log-probability ratio. At a fixed prefix, the sampled log-ratio $\log q_t(y_t)-\log p_t(y_t)$ is an unbiased single-token estimate of $D_{\mathrm{RKL}}(q_t\|p_t)$, and $\nabla_\phi\mathcal L_{\mathrm{local}}(t)$ is an unbiased estimate of its gradient (Appendix~\ref{app:distillation-objectives}). Averaging the local surrogate over valid answer positions yields the response-level training objective:
\begin{equation}
  \mathcal L(y)
    =\frac{1}{M}\sum_{t=1}^{n}m_t\mathcal L_{\mathrm{local}}(t),
  \label{eq:opd-local}
\end{equation}
where $m_t\in\{0,1\}$ selects valid answer positions and $M=\sum_{t=1}^{n}m_t$ is their count. Each sampled rollout receives a single parameter update.

\paragraph{Inference.}
Inference follows the same latent-token computation used during training. Given a question image $I$ and the shared instruction $u$, the adapted student constructs $z_{1:K}$ using Eq.~\ref{eq:latent-recurrence} and applies test-time decoding to the answer distribution in Eq.~\ref{eq:student-sampling}. Deployment uses only the adapted student, with the question image and instruction as its inputs.

%% file: sections/04_benchmark_results.tex
\section{Experiments}
\label{sec:experiments}
\input{tables/one_one_results}

\paragraph{Evaluation overview.}
We evaluate how well current models answer questions presented in images and how \methodname improves this ability. Section~\ref{sec:experimental-setup} describes the experimental setup. Section~\ref{sec:benchmark-evaluation} examines performance across languages and capability categories, together with the effects of question-text access and page layout. Section~\ref{sec:method-experiments} compares \methodname with the base model and teacher and examines its components through ablations. Section~\ref{sec:analysis-experiments} examines the depth and spatial distribution of visual attention during latent computation.

\subsection{Experimental Setup}
\label{sec:experimental-setup}

\paragraph{Models and input conditions.}
We evaluate thirteen mainstream models through APIs and locally deployed weights to examine performance across model families. The local checkpoints include Qwen3-VL~\cite{bai2025qwen3vl}, Qwen3.5~\cite{qwen2026qwen35}, InternVL3.5~\cite{wang2025internvl35}, LLaVA-OneVision-1.5~\cite{an2025llavaonevision15}, and MiniCPM-V~\cite{yao2024minicpmv}. The main evaluation uses \singlequestion pages, with each request containing a complete question image and a shared answering instruction. Additional comparisons examine the effect of providing the source question text alongside the image and of presenting questions in \singlequestion or \multiquestion layouts. Model identifiers and decoding settings are provided in Appendix~\ref{app:model-config}.

\paragraph{Evaluation set and scoring.}
The fixed evaluation set contains 67,297 records, matched by source, split, and question ID. Following the MMLU-Redux annotations~\cite{gema2025mmluredux}, we exclude 269 records from scoring, leaving 67,028 eligible questions. Due to cost constraints, Qwen3.8-Max~\cite{qwen2026qwen38max} is evaluated on 49,255 questions, excluding C-Eval~\cite{huang2023ceval} and MMLU-Redux. The remaining twelve models cover the full set. We report accuracy by language and capability category and calculate overall accuracy across all scored questions. GQA, M, NS, HSS, PA, and GVU denote General Question Answering, Mathematics, Natural Science, Humanities and Social Sciences, Professional and Applied, and General Visual Understanding, respectively. Chinese-SimpleQA~\cite{he2024chinese} and SimpleQA~\cite{wei2024simpleqa} are evaluated using semantic judgments. Source coverage and scoring details are provided in Appendices~\ref{app:evaluation-cohorts} and~\ref{app:parsing}.

\paragraph{Method training.}
We apply \methodname to Qwen3-VL-4B-Instruct~\cite{bai2025qwen3vl}. Unless otherwise specified, we use eight latent tokens ($K=8$). Training settings are provided in Appendix~\ref{app:training}.

\subsection{Evaluation on Raster-200k}
\label{sec:benchmark-evaluation}

\paragraph{Overall performance and capability profiles.}
The evaluation reveals substantial differences in the ability of current models to answer questions presented in images (Tab.~\ref{tab:one-one-results}). Overall accuracy ranges from 28.05\% for MiniCPM-V-2.6~\cite{yao2024minicpmv} to 87.46\% for Gemini-3.8-Flash~\cite{google2026gemini38flash}. Models also exhibit distinct strengths across capability categories. For example, Qwen3-VL-8B~\cite{bai2025qwen3vl} achieves 81.04\% on General Visual Understanding, compared with 19.92\% on General Question Answering and 40.95\% on Mathematics. These differences highlight the challenge of combining visual understanding with the knowledge and reasoning skills required across domains.

\setcounter{topnumber}{1}

\paragraph{Access to question text.}
Across the three representative models in Fig.~\ref{fig:dataset-samples}(a), which span different model families and parameter scales, providing the question text alongside the image substantially improves answering accuracy. These gains indicate that the models already possess substantial reasoning capabilities that can be brought to bear when the question text is available. The performance gap points to a weakness in connecting visual question reading with subsequent reasoning.

\paragraph{Page layout and answering performance.}
Fig.~\ref{fig:batch-comparison} compares \singlequestion and \multiquestion layouts for Qwen3-VL-8B~\cite{bai2025qwen3vl}, InternVL3.5-8B~\cite{wang2025internvl35}, LLaVA-OneVision-1.5-8B~\cite{an2025llavaonevision15}, and MiniCPM-V-2.6~\cite{yao2024minicpmv}. We retain the fixed source splits with complete paired records for all four models, align question IDs and gold answers, and apply the same scoring rules to both layouts. The resulting common set contains 44,369 questions from eight sources, covering five capability categories. The \singlequestion layout yields higher accuracy in all five aggregated categories. The source splits and shared category denominators are specified in Appendix~\ref{app:evaluation-cohorts}.

\input{figures/results/batch_one_one_comparison}

\afterpage{%
  \input{tables/ablations}  \input{tables/ablation_generalization}}

%% file: tables/one_one_results.tex
\begin{table*}[t]
  \centering
  \captionsetup{skip=3pt}
  \caption{\textbf{Model performance on \benchmark.} Models exhibit substantial performance differences across the six capability categories. Scores are accuracies (\%) when models receive \singlequestion pages; Overall aggregates all scored questions, and $\dagger$ marks recorded API service identifiers. $^{*}$Qwen3.8-Max Overall uses 49,255 questions excluding C-Eval and MMLU-Redux; see Appendix~\ref{app:evaluation-cohorts} for the shared-source comparison.}
  \label{tab:one-one-results}
  \fontsize{7}{8}\selectfont
  \setlength{\tabcolsep}{0.1pt}
  \renewcommand{\arraystretch}{0.98}
  \setlength{\aboverulesep}{1.2pt}
  \setlength{\belowrulesep}{1.2pt}
  \renewcommand{\tabularxcolumn}[1]{m{#1}}
  \begin{tabularx}{\textwidth}{@{}L{0.175\textwidth}C{0.045\textwidth}*{9}{Y}@{}}
    \toprule
    \multirow{2}{*}{Model} & \multirow{2}{*}{Params.} & \multicolumn{2}{c}{Task language} & \multicolumn{6}{c}{Capability categories} & \multirow{2}{*}{Overall} \\
    \cmidrule(lr){3-4}\cmidrule(lr){5-10}
      & & Chinese & English & \makecell{General\\Question\\Answering} & Mathematics & \makecell{Natural\\Science} & \makecell{Humanities\\and Social\\Sciences} & \makecell{Professional\\and Applied} & \makecell{General\\Visual\\Understanding} & \\
    \midrule
    \multicolumn{11}{l}{\textit{External API models}} \\
    GPT-5.6-sol~\cite{openai2026gpt56sol}$\dagger$ & -
      & 80.67 & 72.07 & 43.81 & 84.69 & 85.34 & 74.62 & 77.83 & 78.59 & 74.59 \\
    GPT-6-sol~\cite{openai2026gpt6sol}$\dagger$ & -
      & 79.52 & 70.16 & 41.93 & 81.12 & 78.44 & 75.97 & 76.94 & 78.46 & 72.91 \\
    Claude-Sonnet-5~\cite{anthropic2026models}$\dagger$ & -
      & 75.38 & 63.18 & 22.60 & 74.58 & 72.60 & 67.78 & 73.54 & 81.45 & 66.76 \\
    Gemini-3.8-Flash~\cite{google2026gemini38flash}$\dagger$ & -
      & 90.38 & 86.25 & 73.23 & 91.88 & 88.44 & 90.64 & 87.87 & 92.08 & 87.46 \\
    Qwen3.8-Max~\cite{qwen2026qwen38max}$\dagger$ & 2.4T
      & 73.30 & 63.22 & 40.70 & 71.84 & 74.56 & 57.35 & 59.71 & 87.41 & 64.72\rlap{\textsuperscript{*}} \\
    DeepSeek-V4.1-Flash~\cite{deepseekai2026deepseekv41flash}$\dagger$ & 552B
      & 82.40 & 77.73 & 62.28 & 82.47 & 84.78 & 85.23 & 83.90 & 70.39 & 79.10 \\
    GLM-5.3-Flash~\cite{glm5team2026glm5vibecodingagentic,zai2026glm53flash}$\dagger$ & 320B
      & 54.24 & 52.13 & 48.85 & 54.95 & 55.31 & 56.90 & 54.82 & 43.29 & 52.75 \\
    \midrule
    \multicolumn{11}{l}{\textit{Local checkpoint models}} \\
    Qwen3-VL-8B~\cite{bai2025qwen3vl} & 8.77B
      & 62.94 & 41.69 & 19.92 & 40.95 & 48.20 & 51.05 & 47.02 & 81.04 & 47.93 \\
    Qwen3.5-9B~\cite{qwen2026qwen35} & 9.65B
      & 73.02 & 58.80 & 38.87 & 56.65 & 61.79 & 68.01 & 62.77 & 89.22 & 62.97 \\
    InternVL3.5-8B~\cite{wang2025internvl35} & 8.53B
      & 53.98 & 48.60 & 18.08 & 46.06 & 52.23 & 54.33 & 50.96 & 78.16 & 50.18 \\
    LLaVA-OneVision-1.5-8B~\cite{an2025llavaonevision15} & 8.53B
      & 31.81 & 27.00 & 7.77 & 18.11 & 23.19 & 28.28 & 25.24 & 70.67 & 28.41 \\
    MiniCPM-V-2.6~\cite{yao2024minicpmv} & 8.10B
      & 38.49 & 23.72 & 10.36 & 18.73 & 20.95 & 27.45 & 25.40 & 67.38 & 28.05 \\
    Qwen3-VL-4B-Instruct~\cite{bai2025qwen3vl} & 4.44B
      & 43.23 & 36.24 & 14.27 & 34.08 & 35.95 & 37.67 & 34.08 & 78.24 & 38.29 \\
    \midrule
    \methodname\textsubscript{\fontsize{5}{5.5}\selectfont +Qwen3-VL-4B-Instruct} & 4.46B
      & 52.67 & 46.67 & 23.64 & 54.45 & 46.76 & 48.79 & 42.89 & 81.99 & 48.41 \\
    \bottomrule
  \end{tabularx}
  \par\vspace{6pt}
\end{table*}

%% file: figures/results/batch_one_one_comparison.tex
\begin{figure}[t]
  \centering
  \includegraphics[width=\columnwidth]{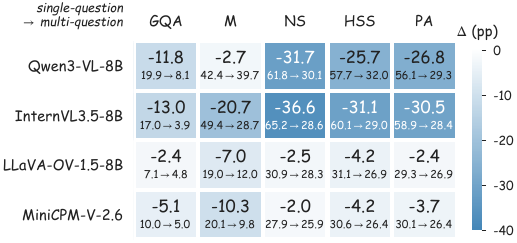}
  \caption{Paired layout comparison on the same 44,369 questions for all four models. Each cell shows the \multiquestion{} minus \singlequestion{} accuracy difference $\Delta$ in percentage points above and \singlequestion $\rightarrow$ \multiquestion accuracy (\%) below. Negative values indicate lower accuracy on \multiquestion{} pages.}
  \label{fig:batch-comparison}
\end{figure}

%% file: tables/ablations.tex
\begin{table}[t]
  \centering
  \captionsetup{skip=3pt}
  \caption{\textbf{Ablation results.} Accuracy (\%) on 10,983 scored questions. Student denotes the unadapted model; adapted variants train language-layer LoRA. I/O denotes additional input-embedding and output-head LoRA. $K$ is the latent count; Obj. is the training objective (CE or OPD). Bold marks the best adapted score per column.}
  \label{tab:ablations}
  \fontsize{7}{8}\selectfont
  \setlength{\tabcolsep}{0.65pt}
  \renewcommand{\arraystretch}{1.08}
  \renewcommand{\tabularxcolumn}[1]{m{#1}}
  \begin{tabularx}{\columnwidth}{@{}L{0.13\columnwidth}C{0.035\columnwidth}C{0.08\columnwidth}C{0.055\columnwidth}*{7}{Y}@{}}
    \toprule
    Variant & $K$ & Obj. & I/O & GQA & M & NS & HSS & PA & GVU & Overall \\
    \midrule
    Student & -- & -- & -- & 17.76 & 42.46 & 37.72 & 42.95 & 38.79 & 51.39 & 37.77 \\
    Teacher & -- & -- & -- & 26.68 & 54.20 & 58.66 & 68.16 & 59.78 & 73.88 & 54.95 \\
    \midrule
    \multirow{4}{*}{Ablation} & 0 & CE & -- & 20.19 & 46.21 & 38.69 & 47.25 & 43.36 & 73.31 & 44.12 \\
     & 0 & OPD & -- & 20.10 & 45.19 & 39.05 & 50.98 & 42.56 & 74.11 & 44.23 \\
     & 0 & CE & $\checkmark$ & 20.75 & 46.37 & 39.66 & 47.34 & 43.70 & 72.97 & 44.40 \\
     & 1 & CE & -- & \textbf{20.88} & 46.50 & 39.84 & 47.90 & 42.86 & 72.35 & 44.24 \\
    \midrule
    \multirow{3}{*}{MP-OPD} & 1 & OPD & $\checkmark$ & 20.84 & 44.78 & 39.66 & 50.33 & 43.02 & 74.62 & 44.47 \\
     & 4 & OPD & $\checkmark$ & 20.75 & 45.68 & \textbf{40.02} & \textbf{51.17} & 43.49 & \textbf{74.84} & 44.91 \\
     & 8 & OPD & $\checkmark$ & 20.70 & \textbf{47.19} & 39.13 & 49.49 & \textbf{44.11} & 74.62 & \textbf{45.08} \\
    \bottomrule
  \end{tabularx}
  \par\vspace{6pt}
\end{table}

%% file: tables/ablation_generalization.tex
\begin{table}[t]
  \centering
  \captionsetup{skip=3pt}
  \caption{\textbf{Generalization ablations.} Accuracy (\%) on 4,983 scored questions from sources absent from adaptation training. Student denotes the unadapted model; adapted variants train language-layer LoRA. I/O denotes additional input-embedding and output-head LoRA. $K$ is the latent count; Obj. is the training objective (CE or OPD). Bold marks the best adapted score per column.}
  \label{tab:generalization-ablations}
  \fontsize{7}{8}\selectfont
  \setlength{\tabcolsep}{0.65pt}
  \renewcommand{\arraystretch}{1.08}
  \renewcommand{\tabularxcolumn}[1]{m{#1}}
  \begin{tabularx}{\columnwidth}{@{}L{0.13\columnwidth}C{0.035\columnwidth}C{0.08\columnwidth}C{0.055\columnwidth}*{7}{Y}@{}}
    \toprule
    Variant & $K$ & Obj. & I/O & GQA & M & NS & HSS & PA & GVU & Overall \\
    \midrule
    Student & -- & -- & -- & 15.86 & 22.63 & 35.92 & 56.88 & 59.19 & 52.81 & 30.30 \\
    Teacher & -- & -- & -- & 23.97 & 32.01 & 53.49 & 77.98 & 74.66 & 59.22 & 40.40 \\
    \midrule
    \multirow{4}{*}{Ablation} & 0 & CE & -- & 18.71 & 30.86 & 35.66 & 51.83 & 59.42 & 61.57 & 34.46 \\
     & 0 & OPD & -- & 19.01 & 29.89 & 38.76 & 55.96 & 58.07 & 64.05 & 35.04 \\
     & 0 & CE & $\checkmark$ & 18.42 & 30.06 & 39.79 & 52.75 & \textbf{59.87} & 64.05 & 34.94 \\
     & 1 & CE & -- & \textbf{19.16} & 29.44 & 39.28 & 50.00 & 58.74 & 63.92 & 34.82 \\
    \midrule
    \multirow{3}{*}{MP-OPD} & 1 & OPD & $\checkmark$ & 18.76 & 30.68 & \textbf{40.31} & 53.21 & 55.61 & 66.80 & 35.32 \\
     & 4 & OPD & $\checkmark$ & 19.11 & 30.15 & 37.98 & 57.34 & 57.40 & \textbf{67.19} & 35.56 \\
     & 8 & OPD & $\checkmark$ & 18.86 & \textbf{31.30} & 38.50 & \textbf{58.26} & 56.50 & 67.06 & \textbf{35.70} \\
    \bottomrule
  \end{tabularx}
  \par\vspace{6pt}
\end{table}

%% file: sections/06_experiments.tex
\subsection{Evaluation and Ablation Studies of MP-OPD}
\label{sec:method-experiments}
\label{sec:ablation-studies}

\paragraph{Bridging the gap to the teacher.}
We compare \methodname with the unadapted base model and the frozen text-privileged teacher on the same 10,983 scored questions (Tab.~\ref{tab:ablations}). The student and base model receive identical question images and instructions; the teacher additionally receives the question text. \methodname improves Overall accuracy from 37.77\% to 45.08\% (+7.31 percentage points), closing nearly half of the gap to the teacher (54.95\%) without answer-label supervision. In the benchmark evaluation (Tab.~\ref{tab:one-one-results}), \methodname also outperforms the same-family Qwen3-VL-8B model~\cite{bai2025qwen3vl}. Gains occur across all six capability categories, with the largest improvement in General Visual Understanding, where the adapted student reaches the teacher's accuracy level. The remaining gaps in Natural Science and Humanities and Social Sciences motivate further study of the reading and reasoning demands of these categories.

\paragraph{Comparison design.}
We compare seven adapted configurations trained on the same 3,070 questions with language-layer LoRA~\cite{hu2022lora}. The variants examine $K\in\{0,1,4,8\}$, additional input-embedding and output-head (I/O) LoRA, and CE versus OPD. Tabs.~\ref{tab:ablations} and~\ref{tab:generalization-ablations} report results on the 10,983-question ablation evaluation set and its 4,983-question unseen-source subset. The latter comprises Chinese-SimpleQA~\cite{he2024chinese}, SimpleQA~\cite{wei2024simpleqa}, MMLU-Redux 2.0~\cite{gema2025mmluredux}, MathVision~\cite{wang2024mathvision}, RealWorldQA~\cite{xai2024realworldqa}, GPQA-Diamond~\cite{rein2023gpqa}, and AIME 2024~\cite{maxwelljia2024aime}, none of which supplies adaptation training questions. Appendix~\ref{app:training} gives source counts and scoring coverage.

\input{figures/results/attention_case}

\paragraph{Transfer to unseen sources.}
\methodname improves Overall accuracy on unseen sources by 5.40 percentage points over the base model (Tab.~\ref{tab:generalization-ablations}), demonstrating transfer beyond the sources used for adaptation. The adapted student exceeds the teacher in General Visual Understanding and approaches it in Mathematics. Transfer remains uneven across categories: Professional and Applied accuracy falls below the base model, while sizable gaps to the teacher remain in General Question Answering, Natural Science, and Humanities and Social Sciences.

\paragraph{Adaptation scope and continuous computation.}
Extending CE adaptation to the input embedding and output head improves aggregate accuracy on both evaluation sets, supporting adaptation at the interfaces used for latent-token feedback and answer prediction. With OPD and adapter scope fixed, increasing $K$ consistently improves Overall accuracy on both sets without adding trainable parameters. Category-level results favor different depths: among MP-OPD variants, $K=8$ performs best in Mathematics and Professional and Applied on the ablation evaluation set, whereas $K=4$ performs better in Natural Science, Humanities and Social Sciences, and General Visual Understanding. Under CE, adding a latent token improves aggregate accuracy but reduces unseen-source Humanities and Social Sciences accuracy.

\paragraph{Supervision on student-generated prefixes.}
At $K=0$ with language-layer adapters, CE already improves substantially over the base model, and OPD provides a further, modest aggregate gain on both evaluation sets. Their supervision differs in where it is applied: CE learns from fixed teacher-generated answers, whereas OPD obtains teacher feedback on the student's own generated prefixes. OPD therefore aligns supervision with the answer histories encountered by the student. Alongside the gains from longer continuous computation under OPD, these results support the combined use of student-trajectory supervision and recurrent reading. Objective definitions and configurations are provided in Appendix~\ref{app:distillation-objectives}.

\subsection{Visual Reading during Latent Computation}
\label{sec:analysis}
\label{sec:analysis-experiments}

\paragraph{Case study.}
To examine how latent computation connects visual reading with subsequent reasoning, we analyze a geometry question that requires combining detailed textual conditions with a labeled incircle diagram. We first inspect which page regions the latent tokens attend to, then examine where this visual interaction occurs across language-model layers, and finally trace access to the latent tokens during answer generation. Attention remains normalized over the complete context; detailed analysis settings and the rationale for head selection are provided in Appendix~\ref{app:attention-protocol}.

\paragraph{Reading text and diagrams.}
Fig.~\ref{fig:attention-case}(a) shows region-selective heads for the first and last latent tokens, $z_1$ and $z_8$. For each latent token, we select the head with the greatest attention mass to the text region and the head with the greatest mass to the diagram region, searching across all layers and heads. At both steps, the text-selected head concentrates attention on the question's textual conditions, while the diagram-selected head attends to the geometric figure. These complementary spatial patterns show that latent computation accesses both forms of evidence needed to solve the question, connecting the written conditions with the depicted geometric relations.

\balance
\paragraph{Visual attention across depth.}
Fig.~\ref{fig:attention-case}(b) shows that additional image attention is concentrated in the early layers of latent computation. Mean page attention in layers 1--9 is 30.97\% for latent queries versus 6.31\% for base answer queries; the difference in layers 10--36 is 2.94 percentage points. This shift allows the model to draw more extensively on visual information in the early layers and encode it into the latent tokens. These representations can then be retrieved during subsequent text generation to support reasoning.

\paragraph{Using latent information during reasoning.}
Fig.~\ref{fig:attention-case}(c) shows selective latent access during answer generation. In this case, latent-reading heads engage strongly for core geometric concepts (\texttt{triangle}, \texttt{ABC}, and \texttt{quadrilateral}), but less for mathematical formatting symbols (\texttt{\$}) or prepositions (\texttt{with}). Peak head-level latent attention is 17.41\% for \texttt{triangle} and 14.66\% for \texttt{ABC}, compared with 8.53\% for the intervening \texttt{\$} and 5.13\% for \texttt{with}. At position 1207, this mass reaches 99.17\% when predicting \texttt{adr}, the middle subword in \texttt{qu / adr / ilateral}. This content-dependent pattern indicates that the model selectively retrieves latent visual information to support reasoning about geometric entities.

%% file: figures/results/attention_case.tex
\begin{figure*}[t]
  \centering
  \includegraphics[width=\textwidth,trim=0 8bp 0 0,clip]{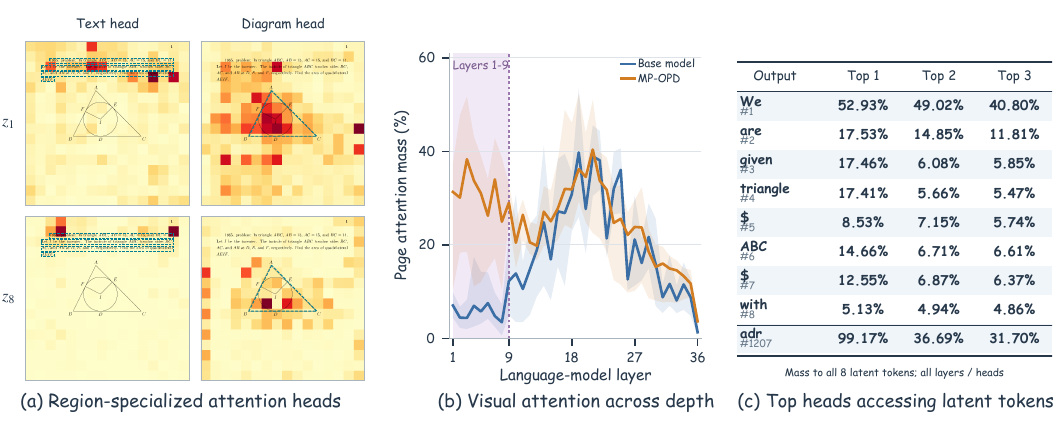}
  \captionsetup{skip=2pt}
  \caption{\textbf{Visual reading in a geometry case.} (a) For each of $z_1$ and $z_8$, we show the head with the highest attention mass to question text and the head with the highest mass to the diagram, selected across all layers. Darker red indicates higher patch attention mass. Head identities, regional masses, and visualization settings are provided in Appendix~\ref{app:attention-protocol}. (b) Layerwise page attention averaged over 32 heads and eight queries; blue and orange bands span base-answer and latent queries, respectively. (c) The three highest head-level attention masses to the eight latent tokens when predicting each labeled output token; corresponding head identities are listed in the appendix. Rows cover output positions 1--8 and \texttt{adr} at position 1207; the boundary query predicts \texttt{We}, and the query consuming \texttt{qu} predicts \texttt{adr}. All probabilities retain normalization over the complete context.}
  \label{fig:attention-case}
  \vspace{5pt}
\end{figure*}

%% file: sections/09_conclusion.tex
\section{Conclusion}
\label{sec:conclusion}

\begingroup
\looseness=-1
In this work, we presented Raster-200k, a bilingual benchmark comprising 206,889 visually-rendered questions from 13 sources across six capabilities, enabling controlled evaluation across text-access conditions and page layouts. Our study of thirteen MLLMs exposes an input-modality gap surpassing 15 percentage points on representative models alongside substantial degradation on \multiquestion pages, underscoring the difficulty of reading and reasoning directly from pixels. To address this challenge, we introduced MP-OPD, a label-free adaptation framework combining recurrent latent tokens with reverse-KL distillation from a text-privileged teacher on student-generated trajectories. MP-OPD strengthens early-layer visual reading, substantially improves answering accuracy, and even surpasses a same-family model with roughly twice the parameters. It also improves accuracy on unseen sources. Together, our benchmark and method provide a solid foundation for advancing pixel-level multimodal understanding and reasoning.
\par
\endgroup

%% file: sections/acknowledgments.tex
\section*{Acknowledgments}

This research was supported by the Fund of the National Natural Science Foundation of China (Grant No.~62576177), Shenzhen Science and Technology Program (QNXMB20250701090801002, JCYJ20250604184027034, JCYJ20240813114237048), Guangdong Basic and Applied Basic Research Foundation (2026A1515011435), the Fundamental Research Funds for the Central Universities (070-63263247), Youth Interdisciplinary Research Project of Nankai University (Grant No.~NKQNJC202620), and the Tianjin Key Laboratory of Visual Computing and Intelligent Perception (VCIP). Additional support was provided by the ``Science and Technology Yongjiang 2035'' key technology breakthrough plan project (2025Z053), Chinese government-guided local science and technology development fund projects (scientific and technological achievement transfer and transformation projects) (254Z0102G), and the National Science Fund of China (Grant No.~62361166670). Computation is supported by the Supercomputing Center of Nankai University (NKSC).

%% file: sections/llm_usage_statement.tex
\section*{LLM Usage Statement}

We used Codex~\cite{openai2026codex} with GPT models~\cite{openai2026models} to assist with implementing \methodname and writing experimental scripts. During manuscript preparation, GPT models~\cite{openai2026models} assisted with language polishing and figure generation and revision, and provided constructive feedback on manuscript structure and clarity. Selected suggestions informed subsequent revisions. Automated scripts extracted quantitative results from experimental output files to populate the tables. The manuscript was drafted primarily by the human authors.

For dataset evaluation, we used GPT-5.6-sol~\cite{openai2026gpt56sol}, GPT-6-sol~\cite{openai2026gpt6sol}, Claude-Sonnet-5~\cite{anthropic2026models}, Gemini-3.8-Flash~\cite{google2026gemini38flash}, Qwen3.8-Max~\cite{qwen2026qwen38max}, DeepSeek-V4.1-Flash~\cite{deepseekai2026deepseekv41flash}, GLM-5.3-Flash~\cite{glm5team2026glm5vibecodingagentic,zai2026glm53flash}, Qwen3-VL-8B~\cite{bai2025qwen3vl}, Qwen3.5-9B~\cite{qwen2026qwen35}, InternVL3.5-8B~\cite{wang2025internvl35}, LLaVA-OneVision-1.5-8B~\cite{an2025llavaonevision15}, MiniCPM-V-2.6~\cite{yao2024minicpmv}, and Qwen3-VL-4B-Instruct~\cite{bai2025qwen3vl}. We further developed and evaluated \methodname to improve visually-rendered question answering.

%% file: sections/supplementary_setup.tex
\clearpage
\appendix
\setcounter{page}{1}
\renewcommand{\thepage}{S\arabic{page}}
\setcounter{figure}{0}
\setcounter{table}{0}
\setcounter{equation}{0}
\renewcommand{\thefigure}{S\arabic{figure}}
\renewcommand{\thetable}{S\arabic{table}}
\renewcommand{\theequation}{S\arabic{equation}}
\renewcommand{\theHfigure}{supp.\arabic{figure}}
\renewcommand{\theHtable}{supp.\arabic{table}}
\renewcommand{\theHequation}{supp.\arabic{equation}}
\maketitlesupplementary
\hypertarget{supplementary-start}{}
\phantomsection
\label{supp:begin}

%% file: sections/10_appendix.tex
\section{Data Sources and Splits}
\label{app:splits}

\raggedbottom
\setcounter{topnumber}{2}
\setlength{\textfloatsep}{8pt plus 2pt minus 1pt}
\setlength{\dbltextfloatsep}{8pt plus 2pt minus 1pt}

\newsavebox{\supppromptbox}
\newcommand{\supppromptheading}[1]{%
  \par\addvspace{6pt}\Needspace{6\baselineskip}%
  \noindent{\raggedright\bfseries #1\par}\nopagebreak[4]%
}
\newenvironment{suppprompt}{%
  \par\addvspace{5pt}\noindent
  \setlength{\fboxsep}{6pt}\setlength{\fboxrule}{0.4pt}%
  \begin{lrbox}{\supppromptbox}%
    \begin{minipage}{\dimexpr\linewidth-2\fboxsep-2\fboxrule\relax}%
      \small\raggedright
}{%
    \end{minipage}%
  \end{lrbox}%
  \fcolorbox{black!35}{black!3}{\usebox{\supppromptbox}}%
  \par\addvspace{5pt}%
}

Tab.~\ref{tab:source-mapping} summarizes how original sources, subject labels, and task definitions determine the six capability categories. We separately aggregate attributes such as language, difficulty, answer format, and layout. For multidisciplinary sources with subject labels, we map questions at the subject level. Original subject and category labels are retained for MMLU~\cite{hendrycks2021mmlu}, MMLU-Redux 2.0~\cite{gema2025mmluredux}, C-Eval~\cite{huang2023ceval}, MMLU-Pro~\cite{wang2024mmlupro}, and MMMU~\cite{yue2024mmmu}. For MMLU auxiliary\_train, we recover eight source families from the official archive by exactly aligning all 99,842 questions, ordered choices, answers, and archive positions with the corresponding source records. RACE~\cite{lai2017race} and MCTest~\cite{richardson2013mctest} contribute 89,193 reading-comprehension questions to General QA; ARC-Easy~\cite{clark2018arc}, ARC-Challenge, OpenBookQA~\cite{mihaylov2018openbookqa}, and the two school-science sources contribute 9,534 questions to Natural Science; and the auxiliary law source contributes 1,115 questions to Professional and Applied. These source families supply the auxiliary mapping, while MMLU dev, validation, and test retain their 57-subject labels.

\input{tables/dataset_statistics}
\input{tables/source_mapping}

Tab.~\ref{tab:dataset-statistics} summarizes source question counts across the included splits. Specifically, we aggregate MMLU~\cite{hendrycks2021mmlu} questions using subject fields and recovered auxiliary source families; separately aggregate the 52 C-Eval~\cite{huang2023ceval} subjects, 57 MMLU-Redux 2.0~\cite{gema2025mmluredux} subjects, and 30 MMMU~\cite{yue2024mmmu} subjects; and use the category field for MMLU-Pro~\cite{wang2024mmlupro}. We include the dev and test splits of MMBench~\cite{liu2024mmbench} en/cn and cc/test. For MathVision~\cite{wang2024mathvision}, we count only the full test set, which contains testmini, to avoid double-counting. The included splits contain 206,889 source question records. MATH~\cite{hendrycks2021math} includes both train and the full test set, with 7,500 and 5,000 questions, respectively; SimpleQA~\cite{wei2024simpleqa} test contains 4,326 questions. Model evaluation uses fixed source-specific evaluation sets, with actual sample coverage recorded for each category and used to determine each model's evaluation denominator.

\subsection{Rendering Configuration}
\label{app:rendering-config}

The \LaTeX{} pipeline uses a $15\,\mathrm{cm}\times15\,\mathrm{cm}$ page template with $1.5\,\mathrm{cm}$ margins. \XeLaTeX{} generates PDF pages, and Ghostscript rasterizes each page at the source-specific resolution of $512\times512$ or $1024\times1024$ pixels. PIL \singlequestion{} canvases are 512 pixels wide, with height adjusted to the content.

For the \multiquestion{} \LaTeX{} pathway, numbered questions are concatenated using the same typesetting template. Content flows onto additional PDF pages as needed, with each page rasterized independently at the fixed canvas size. The template retains its typesetting font settings rather than shrinking an entire question group to fit one image. Consequently, an input can contain several page images. Page density, pagination, and resizing by the model's image processor jointly determine the effective visual detail presented to the model. Each page remains linked to its source question identifiers and answers.

\begin{figure*}[p]
  \centering
  \includegraphics[width=\textwidth]{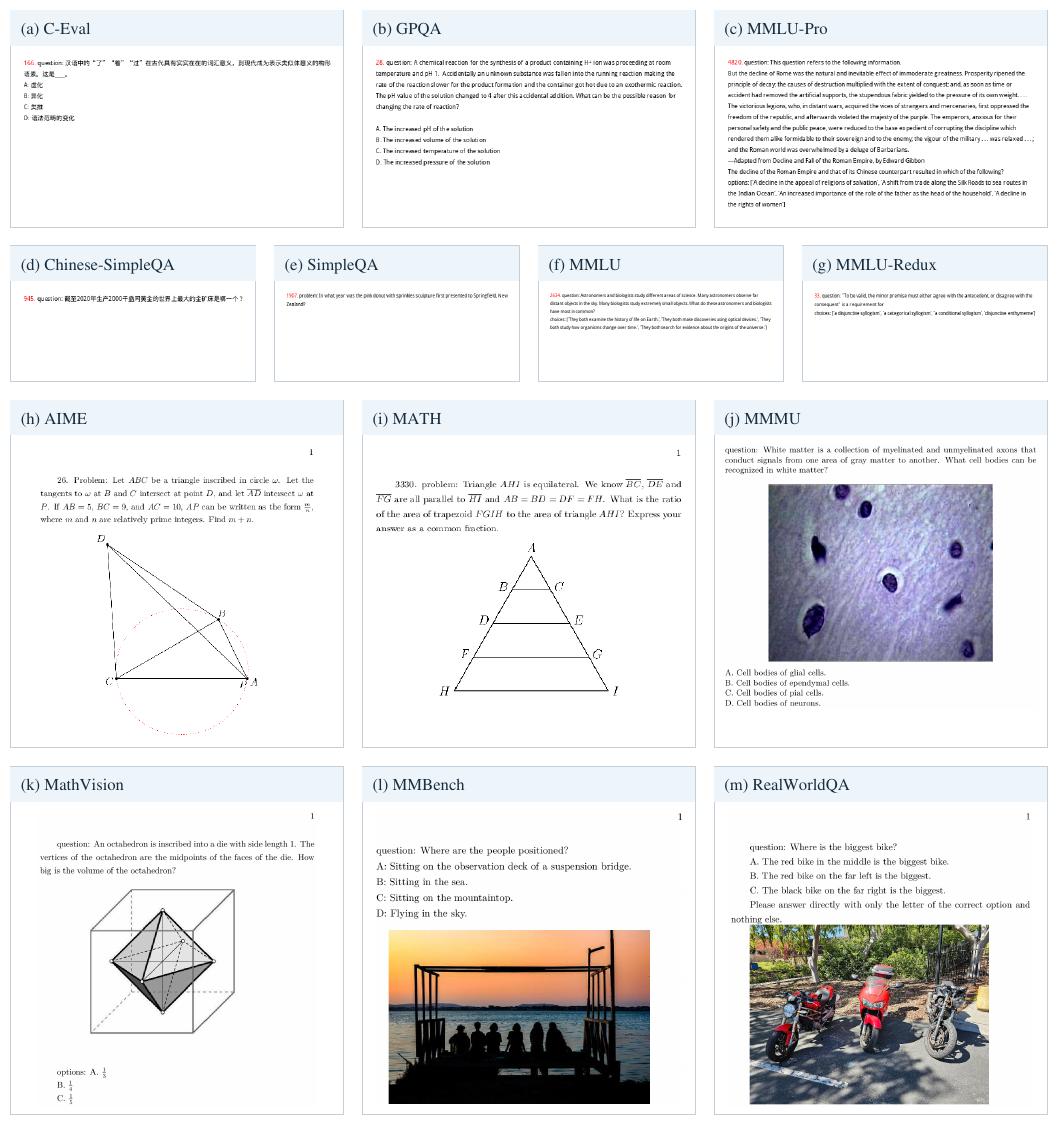}
  \caption{\textbf{Rendered examples from the thirteen source datasets.} Examples retain the source question content and embedded images. The selection illustrates bilingual text, short-answer and multiple-choice questions, mathematical notation, geometric diagrams, scientific imagery, and real-world scenes.}
  \label{fig:source-examples}
\end{figure*}

Fig.~\ref{fig:source-examples} presents rendered examples from all thirteen source datasets, illustrating the range from bilingual question text and mathematical notation to geometric diagrams, microscopy, and natural images.

\subsection{Task Attributes and Evaluation Protocol}
\label{app:dataset-protocol}

\paragraph{Example attributes.}
Questions in each category may contain text, formulas, charts, or real-world images, requiring models to integrate relevant information from the question page. Task language, answer format, and page layout are retained as example attributes for further analysis.

\paragraph{Tasks and layouts.}
Given a question image $I$, a shared instruction $u$, and a target question index $q$, the model generates an answer $y$ to the target question. In the \singlequestion setting, each evaluation instance presents one complete question, including its text, options, and associated images. For the \multiquestion{} layout comparison, we group up to 20 questions from the same source into a \multiquestion input and specify one target question index in each request. The two settings compare independent question reading with target localization among multiple questions, preserving the correspondence between questions and gold answers.

\paragraph{Scoring and aggregation.}
We use fixed source-specific evaluation splits, compute accuracy as the proportion of correctly answered questions, and aggregate results by the six capabilities and task language. When models are evaluated on question images, the question content is provided within the image; the shared instruction specifies the answer format and, in the \multiquestion setting, the target question index. Source-specific answer parsing and scoring are detailed in Appendix~\ref{app:parsing}. The canonical evaluation cohort, source exclusions, and MMLU-Redux scoring policy are specified in Appendix~\ref{app:evaluation-cohorts}. Paired experiments use common questions, identical gold answers, and the same scoring fields. Question-level responses, scores, and source information are saved together. Full prompts and parsing rules appear in Appendices~\ref{app:prompts} and~\ref{app:parsing}.

\input{sections/11_review_evidence}

\afterpage{\afterpage{\clearpage}}

\section{Method Comparisons with the Same Base Model}
\label{app:method-comparison}

Tab.~\ref{tab:method-comparison} organizes the comparison of the unadapted base model, \methodname, and the teacher by language and capability on the ablation evaluation set. Of the 10,993 selected questions, 10,983 meet the scoring eligibility rules, including 4,983 questions from unseen sources. The base model and \methodname receive identical question images and instructions; the teacher additionally receives the question text.

\paragraph{Answer quality and generation behavior.}
The evaluation protocol records final-answer accuracy together with response parseability, empty outputs, repetition, and truncation. It compares strict format matching with permissive answer extraction. All benchmark, paired, method, and ablation evaluations follow the shared scoring rules in Appendix~\ref{app:parsing}.

\input{tables/method_comparison}

\Needspace{11\baselineskip}
\section{Complete Prompts}
\label{app:prompts}

\supppromptheading{C-Eval~\cite{huang2023ceval} \singlequestion.}
\begin{suppprompt}
Select the correct answer from \texttt{A}, \texttt{B}, \texttt{C}, and \texttt{D}. Answer format: \texttt{answer: LETTER}. Example: \texttt{answer: A}
\end{suppprompt}

\supppromptheading{MMLU~\cite{hendrycks2021mmlu}, MMLU-Redux~\cite{gema2025mmluredux}, MMLU-Pro~\cite{wang2024mmlupro}, MMMU~\cite{yue2024mmmu}, and MMBench~\cite{liu2024mmbench} \singlequestion.}
\begin{suppprompt}
Please select the correct answer from the choices. Format: \texttt{answer: LETTER}. Example: \texttt{answer: A}
\end{suppprompt}

\supppromptheading{GPQA-Diamond~\cite{rein2023gpqa} \singlequestion.}
\begin{suppprompt}
Please select the correct answer from the choices in the image. Format: \texttt{answer: LETTER}. Example: \texttt{answer: A}
\end{suppprompt}

\supppromptheading{Mathematical questions: MATH~\cite{hendrycks2021math} and AIME~\cite{maxwelljia2024aime}.}
\begin{suppprompt}
Please answer the question in the image. Format: \texttt{\textbackslash boxed\{answer\}}.
\end{suppprompt}

\supppromptheading{MathVision~\cite{wang2024mathvision} \singlequestion.}
\begin{suppprompt}
Please answer the question in the image. Reason step by step but shortly. Format: \texttt{\textbackslash boxed\{answer\}}. Example: \texttt{\textbackslash boxed\{42\}}
\end{suppprompt}

\supppromptheading{Chinese-SimpleQA~\cite{he2024chinese} \singlequestion.}
\begin{suppprompt}
Answer the question in the image. Answer format: \texttt{answer: ANSWER CONTENT}. Example: \texttt{answer: Beijing}
\end{suppprompt}

\supppromptheading{SimpleQA~\cite{wei2024simpleqa} and RealWorldQA~\cite{xai2024realworldqa} \singlequestion.}
\begin{suppprompt}
Please answer the question in the image. Format: \texttt{answer: your answer}. Example: \texttt{answer: Beijing}
\end{suppprompt}

For \multiquestion inputs, we prepend the format instruction with:
\begin{suppprompt}
There are multiple questions in the image. Answer only question \texttt{question\_id} and ignore the others.
\end{suppprompt}
The Chinese prompts above and this \multiquestion instruction are presented in English translation. The answering instruction specifies the source-specific response format and the target question index.

\section{Answer Parsing and Semantic Scoring}
\label{app:parsing}

Tab.~\ref{tab:scoring-rules} summarizes the scoring rules used in benchmark, paired, method, and ablation evaluations. Answers are first extracted according to the source-specific response format, with option labels normalized where applicable.

\begin{table}[t]
  \centering
  \caption{Question types and answer-scoring rules for all thirteen source datasets. EM denotes exact match after source-specific answer extraction and normalization. Mathematical equivalence uses \texttt{is\_equiv} from \texttt{math\_reward.py}. All semantic judgments use the same frozen Qwen3-VL-8B judge.}
  \label{tab:scoring-rules}
  \small
  \setlength{\tabcolsep}{4pt}
  \renewcommand{\arraystretch}{1.12}
  \begin{tabularx}{\columnwidth}{@{}>{\raggedright\arraybackslash}p{0.32\columnwidth}>{\raggedright\arraybackslash}p{0.28\columnwidth}>{\raggedright\arraybackslash}X@{}}
    \toprule
    Source dataset & Question type & Scoring rule \\
    \midrule
    \rowcolor{black!6}
    AIME 2024~\cite{maxwelljia2024aime} & Short-answer & Mathematical equivalence \\
    C-Eval~\cite{huang2023ceval} & Multiple-choice & EM \\
    \rowcolor{black!6}
    Chinese-SimpleQA~\cite{he2024chinese} & Short-answer & Semantic scoring \\
    GPQA-Diamond~\cite{rein2023gpqa} & Multiple-choice & EM \\
    \rowcolor{black!6}
    MATH~\cite{hendrycks2021math} & Short-answer & Mathematical equivalence \\
    MMBench~\cite{liu2024mmbench} & Multiple-choice & EM \\
    \rowcolor{black!6}
    MMLU~\cite{hendrycks2021mmlu} & Multiple-choice & EM \\
    MMLU-Pro~\cite{wang2024mmlupro} & Multiple-choice & EM \\
    \rowcolor{black!6}
    MMLU-Redux 2.0~\cite{gema2025mmluredux} & Multiple-choice & EM \\
    MMMU~\cite{yue2024mmmu} & Multiple-choice; short-answer & EM \\
    \rowcolor{black!6}
    MathVision~\cite{wang2024mathvision} & Multiple-choice; short-answer & EM for choices; mathematical equivalence for short answers, with numerical and unit normalization \\
    RealWorldQA~\cite{xai2024realworldqa} & Multiple-choice; short-answer & EM \\
    \rowcolor{black!6}
    SimpleQA~\cite{wei2024simpleqa} & Short-answer & Semantic scoring \\
    \bottomrule
  \end{tabularx}
\end{table}

\paragraph{Semantic scoring for SimpleQA~\cite{wei2024simpleqa} and Chinese-SimpleQA~\cite{he2024chinese}.}
We extract and normalize the short answer following \texttt{answer:}. Exact matches are accepted. For the remaining responses, a frozen Qwen3-VL-8B~\cite{bai2025qwen3vl} judge receives the original question, gold answer, and extracted prediction. If no extracted prediction is available, it receives the original answer field. The judge uses greedy decoding at temperature 0, a maximum output length of 1,024 tokens, and disabled thinking. Its labels \texttt{A}, \texttt{B}, and \texttt{C} denote correct, incorrect, and unanswered; only \texttt{A} is correct. Language-specific prompts accept aliases, translated entity names, and equivalent noncontradictory numerical or date expressions. A valid judgment terminates normally with one \texttt{A}/\texttt{B}/\texttt{C} label. Empty answers are incorrect. Among responses that fail exact matching, extracted answers exceeding 1,000 characters or exceeding the judge's context limit are also incorrect. This length rule applies only to those non-exact-match responses; complete answers are retained without truncation. Accuracy uses one correctness label per question. The Chinese and English evaluation sets contain 3,000 and 4,326 questions, respectively.

\section{Models and Inference Configuration}
\label{app:model-config}

Tab.~\ref{tab:model-config} lists the evaluated model identifiers and decoding settings. All listed models use a maximum output length of 4,096 tokens. LLaVA uses greedy generation, while the other API requests specify temperature 0. The LLaVA evaluator permits eight concurrent requests while serializing model inference. Paired conditions use the same model configuration.

\begin{table}[t]
  \centering
  \caption{Evaluated model identifiers and inference configurations. Max output denotes the configured generation-token cap. Concurrency is the maximum number of concurrent evaluation requests.}
  \label{tab:model-config}
  \scriptsize
  \setlength{\tabcolsep}{2pt}
  \begin{tabularx}{\columnwidth}{@{}>{\raggedright\arraybackslash}p{0.27\columnwidth}Xrcc@{}}
    \toprule
    Model & Model / service identifier & \makecell{Max\\output} & Temp. & \makecell{Concur-\\rency} \\
    \midrule
    Qwen3-VL-4B-Instruct~\cite{bai2025qwen3vl} & Qwen3-VL-4B-Instruct & 4,096 & 0 & 8 \\
    Qwen3-VL-8B~\cite{bai2025qwen3vl} & Qwen3-VL-8B-Instruct & 4,096 & 0 & 8--16 \\
    Qwen3.5-9B~\cite{qwen2026qwen35} & qwen3.5-9B & 4,096 & 0 & 8--16 \\
    Qwen3.8-Max~\cite{qwen2026qwen38max} & qwen3.8-max & 4,096 & 0 & 8 \\
    InternVL3.5-8B~\cite{wang2025internvl35} & InternVL3\_5-8B & 4,096 & 0 & 8--16 \\
    LLaVA-OneVision-1.5-8B~\cite{an2025llavaonevision15} & LLaVA-\allowbreak OneVision-\allowbreak 1.5-8B-\allowbreak Instruct & 4,096 & Greedy & 8 \\
    MiniCPM-V-2.6~\cite{yao2024minicpmv} & OpenBMB/\allowbreak MiniCPM-V-2\_6 & 4,096 & 0 & 8 \\
    DeepSeek-V4.1-Flash~\cite{deepseekai2026deepseekv41flash} & deepseek-v4.1-flash & 4,096 & 0 & 8 \\
    GLM-5.3-Flash~\cite{glm5team2026glm5vibecodingagentic,zai2026glm53flash} & glm-5.3-flash & 4,096 & 0 & 8 \\
    GPT-5.6-sol~\cite{openai2026gpt56sol} & gpt-5.6-sol & 4,096 & 0 & 8 \\
    GPT-6-sol~\cite{openai2026gpt6sol} & gpt-6-sol & 4,096 & 0 & 8 \\
    Claude-Sonnet-5~\cite{anthropic2026models} & claude-sonnet-5 & 4,096 & 0 & 4--8 \\
    Gemini-3.8-Flash~\cite{google2026gemini38flash} & gemini-3.8-flash & 4,096 & 0 & 8 \\
    \bottomrule
  \end{tabularx}
\end{table}

\section{Training Parameters}
\label{app:training}

\paragraph{Implementation reference.}
Our distillation code draws on the open-source verl framework~\cite{sheng2024hybridflow}.

\paragraph{Training and test cohorts.}
The adaptation set contains 3,070 questions: 1,000 from MMLU auxiliary training~\cite{hendrycks2021mmlu}, 500 each from MATH train~\cite{hendrycks2021math}, MMBench dev~\cite{liu2024mmbench}, MMMU dev/validation~\cite{yue2024mmmu}, and C-Eval dev/val~\cite{huang2023ceval}, and 70 from MMLU-Pro validation~\cite{wang2024mmlupro}. The fixed 10,993-question method test set contains 1,000 questions from each of these six sources and 4,993 questions from the seven unseen sources listed below. For these six sources, testing uses their source test splits. All method configurations use the same test question IDs. This method cohort is managed separately from the 67,297-record benchmark evaluation set. The scorer incorporates official MMMU and MMBench test labels; eligible denominators additionally follow the source-exclusion and scoring rules in Appendix~\ref{app:parsing}.

\paragraph{Training and decoding configuration.}
The training set contains 3,070 questions, and training runs for two epochs with 6,140 updates, generating one response for one question and performing one update per iteration. We use AdamW with a learning rate of $10^{-5}$ in both epochs and a random seed of 42. Forward computation uses BF16, while trainable master parameters and Adam states remain in FP32. Student sampling uses temperature 1 during training; testing uses greedy decoding with a maximum response length of 2,048 tokens.

\paragraph{Generalization ablation cohort.}
The adaptation set contains questions from MMLU~\cite{hendrycks2021mmlu}, MATH~\cite{hendrycks2021math}, MMBench~\cite{liu2024mmbench}, MMMU~\cite{yue2024mmmu}, C-Eval~\cite{huang2023ceval}, and MMLU-Pro~\cite{wang2024mmlupro}. Filtering the fixed 10,993-question method test set by source identifiers absent from these training data yields a 4,993-question generalization set: 1,000 each from Chinese-SimpleQA~\cite{he2024chinese}, SimpleQA~\cite{wei2024simpleqa}, MMLU-Redux 2.0~\cite{gema2025mmluredux}, and MathVision~\cite{wang2024mathvision}, 765 from RealWorldQA~\cite{xai2024realworldqa}, 198 from GPQA-Diamond~\cite{rein2023gpqa}, and 30 from AIME 2024~\cite{maxwelljia2024aime}. The ablation protocol evaluates all configurations on the same 10,993 test questions, with the 4,993 unseen-source questions forming the generalization set. Overall accuracy pools correct answers over all scored questions in the corresponding set. Scoring follows the source-specific eligibility and scoring rules described above.

\subsection{Training Objectives}
\label{app:distillation-objectives}

The ablation configurations compare CE and reverse-KL OPD using the same base model, training questions, teacher, and privileged inputs. The matched objective comparison uses $K=0$ and language-layer adapters. CE uses fixed responses $\tilde y$ generated greedily by the frozen teacher. Let $m_t$ indicate valid answer positions and $M=\sum_t m_t$. The CE objective is
\begin{equation}
  \mathcal L_{\mathrm{CE}}
  =-\frac{1}{M}\sum_t m_t
    \log\pi_\phi(\tilde y_t\mid x_S,z_{1:K},b,\tilde y_{<t}).
\end{equation}
\paragraph{Sampled reverse-KL OPD.}
For a response $y$ sampled from the on-policy student at temperature 1, let $q_t(v)=\pi_\phi(v\mid x_S,z_{1:K},b,y_{<t})$ and $p_t(v)=p_T(v\mid x_T,y_{<t})$, as defined in Eq.~\ref{eq:opd-conditionals} of the main paper. The student conditions on the image, instruction, latent tokens, answer-boundary token $b$, and sampled prefix; the frozen teacher conditions on the shared image and instruction, the source text, and the same prefix. Using the notation of Eqs.~\ref{eq:opd-token-loss}--\ref{eq:opd-local} of the main paper, the reverse-KL divergence, sampled local surrogate, and response-level objective are
\begin{equation}
\begin{aligned}
 D_{\mathrm{RKL}}(q_t\|p_t)
   &=\sum_{v\in\mathcal V}q_t(v)\log\frac{q_t(v)}{p_t(v)},\\
 \mathcal L_{\mathrm{local}}(t)
   &=\operatorname{sg}\!\left(\log\frac{q_t(y_t)}{p_t(y_t)}\right)\log q_t(y_t),\\
 \mathcal L(y)&=\frac{1}{M}\sum_{t=1}^{n}m_t\mathcal L_{\mathrm{local}}(t).
\end{aligned}
\end{equation}
Here, $y_t\sim q_t(\cdot)$ is obtained from the student rollout, $\operatorname{sg}$ stops gradients through the log-probability ratio, $m_t\in\{0,1\}$ selects valid answer positions, and $M=\sum_{t=1}^{n}m_t$. Each rollout receives a single parameter update. Teacher scores and the log-ratio coefficient are detached; gradients pass through recomputed student probabilities and recurrent latent tokens to the trainable student parameters. Gold answers provide evaluation labels. CE instead uses fixed teacher-generated trajectories. Both objectives average over valid answer tokens and use the same question order, number of updates, and learning rate.

For a fixed prefix $y_{<t}$, the teacher distribution is constant with respect to $\phi$. The local gradient is
\[
\begin{gathered}
\nabla_\phi D_{\mathrm{RKL}}(q_t\|p_t)
=\mathbb E_{y_t\sim q_t}\!\left[\nabla_\phi\mathcal L_{\mathrm{local}}(t)\right]\\
=\mathbb E_{v\sim q_t}\!\left[
\log\frac{q_t(v)}{p_t(v)}\,\nabla_\phi\log q_t(v)\right].
\end{gathered}
\]
The additional constant term from differentiating $q_t\log q_t$ vanishes because $\mathbb E_{v\sim q_t}[\nabla_\phi\log q_t(v)]=0$. A single sampled token therefore gives an unbiased estimator of this fixed-prefix local gradient. Gradients propagate through the student's recomputed latent-token path with sampled prefix tokens held fixed; future-return (policy-gradient) terms capturing how earlier token choices affect downstream sequence losses are omitted.

\paragraph{Complete ablation configurations.}
The seven adapted configurations are $(K,\mathrm{scope},\mathrm{objective})=(0,\mathrm{LM},\mathrm{CE})$, $(0,\mathrm{LM},\mathrm{OPD})$, $(1,\mathrm{LM},\mathrm{CE})$, $(0,\mathrm{LM+I/O},\mathrm{CE})$, and $(K,\mathrm{LM+I/O},\mathrm{OPD})$ for $K=1,4,8$. LM denotes language-layer LoRA; I/O denotes additional LoRA adapters in the input embedding and output head. The unadapted base model and text-privileged teacher provide two further references. Configurations with latent tokens reuse hidden states directly. All LoRA adapters use rank 8, alpha 16, and zero dropout, and the vision encoder remains frozen.

\begin{table}[t]
  \centering
  \caption{Hyperparameters and implementation settings for \methodname and its ablation variants.}
  \label{tab:training-config}
  \scriptsize
  \begin{tabularx}{\columnwidth}{@{}l>{\raggedleft\arraybackslash}X@{}}
    \toprule
    Parameter & Value \\
    \midrule
    Base model & Qwen3-VL-4B~\cite{bai2025qwen3vl} \\
    Latent tokens $K$ & 0, 1, 4, 8 \\
    Main latent-token mapping & Identity \\
    OPD estimator & sampled reverse-KL $k_1$ \\
    Gradient norm clip & 1.0 \\
    LoRA~\cite{hu2022lora} rank / alpha / dropout & 8 / 16 / 0 \\
    Language-layer LoRA targets & \makecell[r]{Q, K, V, O,\\gate, up, down} \\
    KL temperature & 1 \\
    Offline teacher trajectories / question & 1 \\
    Offline teacher decoding & Greedy \\
    Offline teacher max response tokens & 2,048 \\
    Optimizer & AdamW \\
    Learning rate & $10^{-5}$ \\
    Train samples / epochs & 3,070 / 2 \\
    Batch size / accumulation & 1 / 1 \\
    Sampling temperature / top-k & 1 / 0 \\
    Max response tokens & 2,048 \\
    Random seed & 42 \\
    Forward / optimizer precision & BF16 / FP32 \\
    Training hardware & 1 NVIDIA A40 (48 GB) \\
    Python / PyTorch & 3.10.12 / 2.9.0 \\
    CUDA / Transformers & 12.8 / 4.57.1 \\
    PEFT / Accelerate & 0.20.0 / 1.14.0 \\
    \bottomrule
  \end{tabularx}
\end{table}

\section{Visual Attention Analysis}
\label{app:attention-protocol}
\setcounter{topnumber}{2}
\setcounter{totalnumber}{5}

This appendix provides the settings and supplementary evidence for the three stages of the case study in Sec.~\ref{sec:analysis}: region-selective latent reading in Fig.~\ref{fig:attention-case}(a), visual attention across depth in Fig.~\ref{fig:attention-case}(b), and latent access during answer generation in Fig.~\ref{fig:attention-case}(c).

\paragraph{Sample and model pair.}
We analyze the MATH~\cite{hendrycks2021math} test question identified as \texttt{math/./test/1864} (rendered as problem 1865). The question text gives $AB=13$, $AC=15$, and $BC=14$, defines the incenter and three tangency points, and asks for the area of quadrilateral $AEIF$. The rendered diagram depicts these labeled geometric relations. Both models receive the same original $512\times512$ question page and public instruction. We compare the unadapted base model with the MP-OPD checkpoint after 6,140 updates, using eight latent tokens and language-layer plus I/O LoRA, with the pretrained backbone frozen. The page corresponds to a $16\times16$ grid of merged visual tokens.

\input{tables/attention_latent_region_heads}

\begin{figure}[t]
  \centering
  \includegraphics[width=\columnwidth]{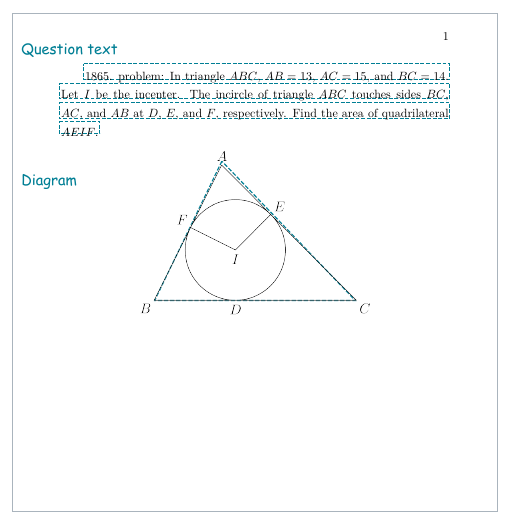}
  \caption{\textbf{Case input and annotated regions.} Original question used in the case study. Dashed outlines identify the question-text lines and geometric diagram used to select region-specialized heads. The diagram mask also includes its letter labels.}
  \label{fig:attention-spatial}
\end{figure}

\paragraph{Observational attention extraction.}
We retain the native SDPA forward path and separately compute the final query's scaled query--key softmax in all 36 language-model layers and all 32 attention heads. Saved probabilities are reduced in FP64. This records language-model attention to cached visual and latent keys.

\paragraph{Query definitions and aggregation.}
A latent query is the forward step consuming $z_i$. An answer query consumes a generated token $y_i$ and predicts the next token; the boundary query consumes $b$ and predicts $y_1$. The first eight generated tokens are identical in both models: \texttt{We / are / given / triangle / \$ / ABC / \$ / with}. We summarize the base model's first eight answer queries, MP-OPD's eight latent queries, and its first eight answer queries separately. For query set $\mathcal Q$, layer set $\mathcal D$, and key region $\mathcal S$, the reported mass is
\begin{equation}
A(\mathcal Q,\mathcal D,\mathcal S)=
\frac{1}{|\mathcal Q||\mathcal D|H}
\sum_{q\in\mathcal Q}\sum_{\ell\in\mathcal D}\sum_{h=1}^{H}
\sum_{p\in\mathcal S}w_{\mathcal S}(p)\,a_{\ell,h,q,p},
\end{equation}
where $H=32$ and $a_{\ell,h,q,p}$ is normalized over all causally available context keys. For spatial regions, $w_{\mathcal S}(p)$ is the fraction of visual patch $p$ inside the region. Whole-image and latent mass use unit weights over all visual keys and the eight latent-token keys, respectively. The early-layer summary uses layers 1--9; the depth profile includes all 36 layers. Shaded bands span the eight queries after head averaging.

\paragraph{Controlled prefix alignment.}
Both the base model and MP-OPD derive the target area of 28. Their identical eight-token opening aligns the answer-query contexts used for the cross-model attention comparison.

\paragraph{Why inspect individual attention heads?}
Attention heads can serve distinct functions, so averaging their maps can dilute spatially concentrated patterns carried by a small subset of heads. Wu et al.~\cite{wu2025retrieval} identify sparse, context-dependent retrieval heads and show through targeted head ablations that they contribute disproportionately to retrieving input information. In multimodal models, OPERA~\cite{huang2024opera} uses a maximum across heads to expose strong token-level attention patterns in its analysis of knowledge aggregation. These findings motivate head-level inspection when examining where individual latent queries read text and diagrams and which heads access latent tokens during decoding. Accordingly, Fig.~\ref{fig:attention-case}(a) ranks heads by attention mass to each annotated region, and Fig.~\ref{fig:attention-case}(c) ranks them by mass to the latent tokens. The selected maps expose the strongest region-specific patterns in this case; Fig.~\ref{fig:attention-case}(b) and Tab.~\ref{tab:attention-regions} retain the all-head averages to describe aggregate attention allocation.

\begin{figure*}[p]
  \centering
  \includegraphics[width=\textwidth]{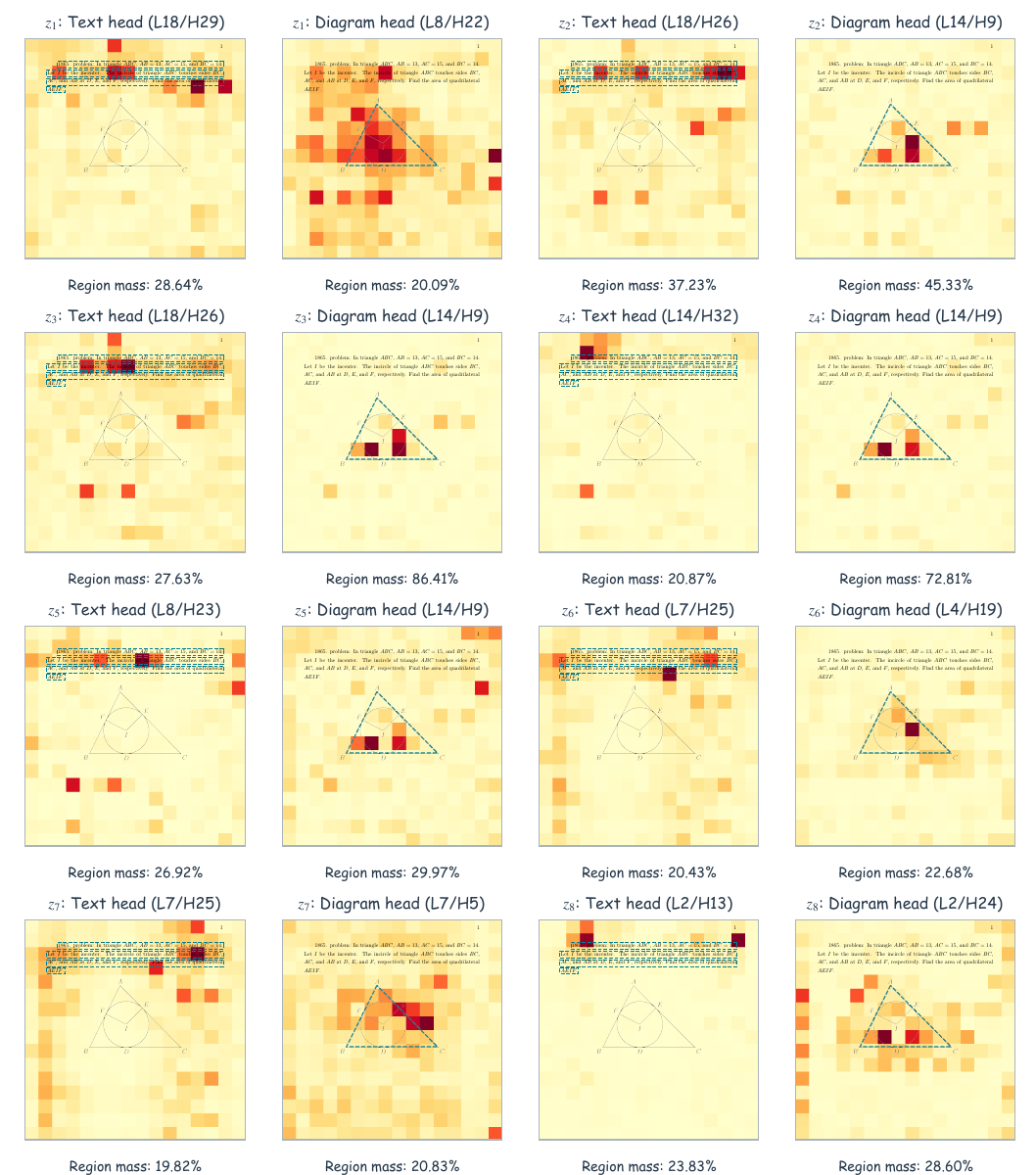}
  \caption{\textbf{Region-specialized attention heads for all eight latent tokens.} Each latent has a text-selected and a diagram-selected head, chosen by the largest area-weighted regional mass across all layers and heads. Darker red indicates higher patch attention mass, with an independent square-root scale per panel, as in Fig.~\ref{fig:attention-case}(a). Values below each map are raw regional masses with full-context normalization; head identities appear in Tab.~\ref{tab:latent-region-heads}. The $z_1$ and $z_8$ maps reproduce the head selection and attention values in the main figure.
  }
  \label{fig:latent-region-heads-all}
\end{figure*}

\paragraph{Selection of region-sensitive latent heads.}
The text mask covers the four question lines, and the diagram mask covers the triangle interior, boundary, and letter labels (Fig.~\ref{fig:attention-spatial}). Each $32\times32$ visual patch is weighted by the fraction of its area inside the selected region. Page numbers and surrounding background lie outside both masks. For every latent query $z_i$, $i=1,\ldots,8$, and each region, we rank all $36\times32$ layer--head pairs by their weighted raw attention mass and select the highest-ranked head. Tab.~\ref{tab:latent-region-heads} reports all sixteen selected heads and their regional masses. Fig.~\ref{fig:latent-region-heads-all} shows the corresponding maps for all eight latent tokens, extending the $z_1$ and $z_8$ examples in Fig.~\ref{fig:attention-case}(a). The selected pairs for $z_1$ are L18/H29 (text, 28.64\%) and L8/H22 (diagram, 20.09\%); those for $z_8$ are L2/H13 (text, 23.83\%) and L2/H24 (diagram, 28.60\%). Each full-page map uses the same independent square-root color scale as the main figure, from zero to its own largest patch mass, without clipping. Dashed outlines identify the selection region. The original PDF text and diagram are overlaid at their original positions for legibility.

\paragraph{Attention magnitude and positional structure.}
StreamingLLM~\cite{xiao2024streamingllm} shows that initial tokens can receive high attention despite limited semantic relevance, establishing that attention magnitude also reflects positional structure. Our head-selection scores therefore target explicitly annotated question-text and diagram regions, and the displayed maps retain the full page, including its background. All reported masses use the original softmax normalization over the complete causal context.

\paragraph{Depth profiles and supplementary spatial averages.}
Fig.~\ref{fig:attention-case}(b) averages direct attention to all visual keys over 32 heads, separately for each layer and query group. Tab.~\ref{tab:attention-regions} supplements this depth profile with spatial averages over layers 1--9, using the masks in Fig.~\ref{fig:attention-spatial}. Background comprises all remaining pixels, including margins, inter-line space, and the page number. We allocate each patch's attention mass according to the fraction of its original $32\times32$ pixel area covered by each mask, assuming uniform attribution within that patch. The three weights sum to one for every visual patch, so the regional masses sum to full-page mass. Averaged across layers 1--9, all 32 heads, and eight queries, latent attention allocates 2.27\% to text and 1.80\% to the diagram, compared with 0.75\% and 0.40\% for base answer queries. The corresponding background masses are 26.91\% and 5.16\%; the full-page masses remain 30.97\% and 6.31\%. The MP-OPD answer row summarizes direct attention to the image after consuming output tokens 1--8; the prediction-aligned analysis below instead measures attention to latent keys when predicting output tokens 1--8 and 1207.
\input{tables/attention_regions}
\input{tables/attention_head_rankings}

\paragraph{Answer-token rankings for latent access.}
Fig.~\ref{fig:attention-case}(c) labels each row by the next output token predicted by the observed forward step. Output position 1 (\texttt{We}) uses the boundary query consuming $b$; positions 2--8 use queries consuming output tokens 1--7. The later row labels \texttt{adr} at output position 1207 and uses the query consuming \texttt{qu} at position 1206. For each prediction step, we sum attention over latent keys $z_1,\ldots,z_8$ and rank all layer--head pairs. Each cell in Fig.~\ref{fig:attention-case}(c) reports one head's raw mass, without averaging across heads or layers. Tab.~\ref{tab:attention-head-rankings} lists the corresponding layer and head identities for all nine prediction positions. The three strongest heads when predicting \texttt{We} are L20/H21 (52.93\%), L29/H31 (49.02\%), and L6/H9 (40.80\%). When predicting \texttt{adr}, they are L1/H21 (99.17\%), L1/H24 (36.69\%), and L1/H22 (31.70\%).

\section{Data Licensing and Release Policy}
\label{app:licenses}

The release policy associates each source with its official page, revision, license, redistribution conditions, and attribution requirements. Distribution follows the original terms. For sources without confirmed permission for redistribution or derivative rendering, the release is limited to source indices, conversion scripts, and reconstruction instructions.

\section{Reproducibility Protocol}
\label{app:update-rules}

Benchmark aggregation matches records by source, split, and question ID, checks gold-answer and rendered-input correspondence, and computes numerators and denominators from question-level scores. Records outside the specified evaluation splits are excluded. Paired experiments retain common question IDs and scoring rules. Model identifiers, input conditions, decoding settings, prompt templates, training parameters, and scoring conventions are specified in the preceding appendices.

%% file: tables/dataset_statistics.tex
\begin{table}[t]
  \centering
  \caption{Subset names and sizes for the six capability categories of \benchmark. Source question records are counted across the included splits; capability assignments follow the original subject and category labels. Abbreviations follow the English category names; M denotes Mathematics. Language aggregates \rastersubset{C} (Chinese) and \rastersubset{E} (English) form a partition orthogonal to the capability categories. Compact split labels omit the Raster-200k- prefix.}
  \label{tab:dataset-statistics}
  \scriptsize
  \setlength{\tabcolsep}{3pt}
  \begin{tabularx}{\columnwidth}{@{}lXr@{}}
    \toprule
    Subset & Category & Questions \\
    \midrule
    \rastersubset{GQA} & General Question Answering & 98,637 \\
    \rastersubset{M} & Mathematics & 20,365 \\
    \rastersubset{NS} & Natural Science & 20,673 \\
    \rastersubset{HSS} & Humanities \& Social Sciences & 13,516 \\
    \rastersubset{PA} & Professional \& Applied & 28,903 \\
    \rastersubset{GVU} & General Visual Understanding & 24,795 \\
    \midrule
    Total & & \textbf{206,889} \\
    \bottomrule
  \end{tabularx}
\end{table}

%% file: tables/source_mapping.tex
\begin{table}[t]
  \centering
  \caption{Mapping from original sources to the six capability subsets of \benchmark. \rasternamingnote A source may contribute to multiple categories according to its subjects or task types.}
  \label{tab:source-mapping}
  \scriptsize
  \setlength{\tabcolsep}{1.5pt}
  \begin{tabularx}{\columnwidth}{@{}Xrrrrrrr@{}}
    \toprule
    Original source & GQA & M & NS & HSS & PA & GVU & Total \\
    \midrule
    AIME 2024~\cite{maxwelljia2024aime} & -- & 30 & -- & -- & -- & -- & 30 \\
    C-Eval~\cite{huang2023ceval} & -- & 950 & 2,107 & 3,080 & 7,811 & -- & 13,948 \\
    Chinese-SimpleQA~\cite{he2024chinese} & 3,000 & -- & -- & -- & -- & -- & 3,000 \\
    GPQA-Diamond~\cite{rein2023gpqa} & -- & -- & 198 & -- & -- & -- & 198 \\
    MATH~\cite{hendrycks2021math} & -- & 12,500 & -- & -- & -- & -- & 12,500 \\
    MMBench~\cite{liu2024mmbench} & -- & -- & -- & -- & -- & 24,030 & 24,030 \\
    MMLU~\cite{hendrycks2021mmlu} & 90,182 & 1,349 & 11,462 & 4,453 & 8,254 & -- & 115,700 \\
    MMLU-Pro~\cite{wang2024mmlupro} & 929 & 1,356 & 3,163 & 1,693 & 4,961 & -- & 12,102 \\
    MMLU-Redux 2.0~\cite{gema2025mmluredux} & 200 & 600 & 1,000 & 1,300 & 2,600 & -- & 5,700 \\
    MMMU~\cite{yue2024mmmu} & -- & 540 & 2,743 & 2,990 & 5,277 & -- & 11,550 \\
    MathVision~\cite{wang2024mathvision} & -- & 3,040 & -- & -- & -- & -- & 3,040 \\
    RealWorldQA~\cite{xai2024realworldqa} & -- & -- & -- & -- & -- & 765 & 765 \\
    SimpleQA~\cite{wei2024simpleqa} & 4,326 & -- & -- & -- & -- & -- & 4,326 \\
    \midrule
    Total & 98,637 & 20,365 & 20,673 & 13,516 & 28,903 & 24,795 & \textbf{206,889} \\
    \bottomrule
  \end{tabularx}
\end{table}

%% file: sections/11_review_evidence.tex
\subsection{Evaluation Cohorts and Aggregation}
\label{app:evaluation-cohorts}

\paragraph{Corpus and adaptation cohorts.}
The 206,889-record corpus includes source training, development, and evaluation splits. The method uses 3,070 adaptation questions and a fixed 10,993-question test set, distinct from the full benchmark evaluation set. Appendix~\ref{app:training} specifies their source composition and scoring requirements.

\paragraph{Canonical evaluation protocol.}
The benchmark uses 67,297 source records, matched by source, split, question ID, gold answer, and rendered input. MMLU-Redux~\cite{gema2025mmluredux} uses corrected labels for wrong-ground-truth items; ambiguous, unanswerable, and invalid-correction items are excluded. These 269 exclusions leave 67,028 questions eligible for scoring. Twelve models cover this full set, including semantic judgments for the 7,326 SimpleQA~\cite{wei2024simpleqa} and Chinese-SimpleQA~\cite{he2024chinese} questions. Qwen3.8-Max~\cite{qwen2026qwen38max} covers 49,255 questions, excluding C-Eval~\cite{huang2023ceval} and MMLU-Redux. Tabs.~\ref{tab:coverage-denominators} and~\ref{tab:source-coverage} give denominators and source coverage. Empty responses remain in the denominator and are incorrect.

\paragraph{Fixed source splits.}
Tab.~\ref{tab:source-coverage} lists the source names, evaluation splits, and eligible question counts. MMLU-Redux 2.0~\cite{gema2025mmluredux} contributes 5,431 eligible questions from 5,700 records. The splits named \texttt{train} in AIME 2024~\cite{maxwelljia2024aime}, Chinese-SimpleQA~\cite{he2024chinese}, and GPQA-Diamond~\cite{rein2023gpqa} serve as evaluation sets and are separate from the method adaptation data.

\input{tables/review_coverage}
\input{tables/review_sources}

\paragraph{Shared-source comparison.}
Tab.~\ref{tab:common-source-results} compares all 13 models on the same 41,929 questions from ten source/language splits: AIME 2024~\cite{maxwelljia2024aime}, MMLU~\cite{hendrycks2021mmlu}, GPQA-Diamond~\cite{rein2023gpqa}, MATH~\cite{hendrycks2021math}, MMLU-Pro~\cite{wang2024mmlupro}, MMMU~\cite{yue2024mmmu}, MathVision~\cite{wang2024mathvision}, MMBench English and Chinese~\cite{liu2024mmbench}, and RealWorldQA~\cite{xai2024realworldqa}. Micro accuracy weights questions equally; macro accuracy weights the ten source/language splits equally.

\input{tables/review_common}

\paragraph{Modality and layout cohorts.}
Fig.~\ref{fig:batch-comparison} uses the same 44,369 questions for all four models. We retain complete fixed source splits with paired records under both layouts and align question IDs, gold answers, and rendered-page sets. The cohort comprises AIME 2024~\cite{maxwelljia2024aime} train (30), Chinese-SimpleQA~\cite{he2024chinese} train (3,000), SimpleQA~\cite{wei2024simpleqa} test (4,326), MMLU~\cite{hendrycks2021mmlu} test (14,042), GPQA-Diamond~\cite{rein2023gpqa} train (198), MATH~\cite{hendrycks2021math} test (5,000), C-Eval~\cite{huang2023ceval} test (12,342), and MMLU-Redux 2.0~\cite{gema2025mmluredux} test (5,431 eligible questions). Source splits named train serve only as evaluation sets in this comparison. Both factual question-answering sources have complete semantic judgments under both layouts; the same 269 unscorable MMLU-Redux records are excluded for every model and layout. All models use the same rendered-page sets. Tab.~\ref{tab:paired-cohorts} gives the shared category denominators. GVU is omitted because these sources contain no questions assigned to that category.

The motivation panel in Fig.~\ref{fig:dataset-samples}(a) evaluates GPT-6-sol~\cite{openai2026gpt6sol}, InternVL3.5-8B~\cite{wang2025internvl35}, and Qwen3-VL-8B~\cite{bai2025qwen3vl}, representing different model families and parameter scales. All three show substantial performance gains when question text is provided alongside the image. Each comparison uses the same 67,297 source records, yielding 67,028 eligible paired questions after applying the MMLU-Redux~\cite{gema2025mmluredux} scoring policy. Both SimpleQA~\cite{wei2024simpleqa} sources have complete semantic judgments in both input conditions. 

Tab.~\ref{tab:question-text-access} reports the paired accuracy by capability category and overall for these three models.

\input{tables/question_text_access}
\input{tables/review_pairs}

\paragraph{Category interpretation.}
Source subject fields and task definitions determine the six operational categories. Appendix~\ref{app:splits} details the recovered MMLU~\cite{hendrycks2021mmlu} auxiliary source families and their category assignments. Overall, MMLU contributes 90,182 of GQA's 98,637 records (91.4\%); its auxiliary records are part of the corpus and adaptation pool, while the benchmark table uses MMLU test.

\subsection{Benchmark Comparison Dimensions}
\label{app:benchmark-dimensions}

Fig.~\ref{fig:benchmark-comparison}(b) maps documented tasks into our capability taxonomy. A checkmark indicates a task satisfying the corresponding category definition; a dash indicates that such coverage was not established from the cited benchmark description. DocVQA~\cite{mathew2021docvqa}'s original task is document reading and layout-based answering. Its task and input type are shown alongside the other benchmarks in Tab.~\ref{tab:benchmark-original-tasks}. Reported collection sizes follow each source's split conventions; Raster-200k's count covers its source splits, including adaptation resources.

\begin{table}[t]
\centering
\caption{Original task and input dimensions complementing the capability mapping in Fig.~\ref{fig:benchmark-comparison}(b).}
\label{tab:benchmark-original-tasks}
\scriptsize
\setlength{\tabcolsep}{3pt}
\begin{tabularx}{\columnwidth}{@{}>{\raggedright\arraybackslash}p{0.23\columnwidth}>{\raggedright\arraybackslash}X>{\raggedright\arraybackslash}X@{}}
\toprule
Benchmark & Original task focus & Input organization \\
\midrule
TextVQA~\cite{singh2019textvqa} & Scene-text question answering & Natural scenes containing text \\
DocVQA~\cite{mathew2021docvqa} & Document-image question answering & Document pages with text and layout \\
ChartQA~\cite{masry2022chartqa} & Visual and logical reasoning over charts & Charts and their textual elements \\
PixelWorld~\cite{lyu2025pixelworld} & Heterogeneous language and multimodal tasks & Unified pixel-space representations \\
REST+~\cite{vansprang2026rest} & Consistency across equivalent input modalities & Text and rendered inputs under varied conditions \\
Reading, Not Thinking~\cite{sun2026readingnotthinking} & Modality gaps and reasoning behavior & Questions presented as text or images across seven benchmarks \\
\benchmark & Bilingual question reading across subject domains & Question pages with formulas, diagrams, and native images; \singlequestion{} and \multiquestion{} pairs \\
\bottomrule
\end{tabularx}
\end{table}

%% file: tables/review_coverage.tex
\begin{table*}[t]
\centering
\caption{Evaluated question counts by language and capability category. A fraction $n/N$ denotes evaluation on a subset of $N$ eligible questions.}
\label{tab:coverage-denominators}
\scriptsize
\setlength{\tabcolsep}{2.5pt}
\begin{tabular*}{\textwidth}{@{\extracolsep{\fill}}lrrrrrrrr@{}}
\toprule
Model & Chinese & English & GQA & M & NS & HSS & PA & GVU \\
\midrule
GPT-5.6-sol~\cite{openai2026gpt56sol} & 19,671 & 47,357 & 9,314 & 9,319 & 8,037 & 9,861 & 21,074 & 9,423 \\
GPT-6-sol~\cite{openai2026gpt6sol} & 19,671 & 47,357 & 9,314 & 9,319 & 8,037 & 9,861 & 21,074 & 9,423 \\
Claude-Sonnet-5~\cite{anthropic2026models} & 19,671 & 47,357 & 9,314 & 9,319 & 8,037 & 9,861 & 21,074 & 9,423 \\
Gemini-3.8-Flash~\cite{google2026gemini38flash} & 19,671 & 47,357 & 9,314 & 9,319 & 8,037 & 9,861 & 21,074 & 9,423 \\
Qwen3.8-Max~\cite{qwen2026qwen38max} & 7,329/19,671 & 41,926/47,357 & 9,133/9,314 & 7,905/9,319 & 5,224/8,037 & 5,901/9,861 & 11,669/21,074 & 9,423 \\
DeepSeek-V4.1-Flash~\cite{deepseekai2026deepseekv41flash} & 19,671 & 47,357 & 9,314 & 9,319 & 8,037 & 9,861 & 21,074 & 9,423 \\
GLM-5.3-Flash~\cite{glm5team2026glm5vibecodingagentic,zai2026glm53flash} & 19,671 & 47,357 & 9,314 & 9,319 & 8,037 & 9,861 & 21,074 & 9,423 \\
Qwen3-VL-8B~\cite{bai2025qwen3vl} & 19,671 & 47,357 & 9,314 & 9,319 & 8,037 & 9,861 & 21,074 & 9,423 \\
Qwen3.5-9B~\cite{qwen2026qwen35} & 19,671 & 47,357 & 9,314 & 9,319 & 8,037 & 9,861 & 21,074 & 9,423 \\
InternVL3.5-8B~\cite{wang2025internvl35} & 19,671 & 47,357 & 9,314 & 9,319 & 8,037 & 9,861 & 21,074 & 9,423 \\
LLaVA-OneVision-1.5-8B~\cite{an2025llavaonevision15} & 19,671 & 47,357 & 9,314 & 9,319 & 8,037 & 9,861 & 21,074 & 9,423 \\
MiniCPM-V-2.6~\cite{yao2024minicpmv} & 19,671 & 47,357 & 9,314 & 9,319 & 8,037 & 9,861 & 21,074 & 9,423 \\
Qwen3-VL-4B-Instruct~\cite{bai2025qwen3vl} & 19,671 & 47,357 & 9,314 & 9,319 & 8,037 & 9,861 & 21,074 & 9,423 \\
\bottomrule
\end{tabular*}
\end{table*}

%% file: tables/review_sources.tex
\begin{table}[t]
\centering
\caption{Source-split coverage of the canonical evaluation set. All twelve models other than Qwen3.8-Max cover every listed source. A checkmark denotes complete scored coverage; a dash denotes an unevaluated source.}
\label{tab:source-coverage}
\scriptsize
\setlength{\tabcolsep}{2pt}
\begin{tabularx}{\columnwidth}{@{}Xl rcc@{}}
\toprule
Source & Split & \makecell{Eligible\\questions} & \makecell{Other\\twelve\\models} & \makecell{Qwen3.8-\\Max} \\
\midrule
AIME 2024~\cite{maxwelljia2024aime} & train & 30 & $\checkmark$ & $\checkmark$ \\
Chinese-SimpleQA~\cite{he2024chinese} & train & 3,000 & $\checkmark$ & $\checkmark$ \\
SimpleQA~\cite{wei2024simpleqa} & test & 4,326 & $\checkmark$ & $\checkmark$ \\
MMLU~\cite{hendrycks2021mmlu} & test & 14,042 & $\checkmark$ & $\checkmark$ \\
GPQA-Diamond~\cite{rein2023gpqa} & train & 198 & $\checkmark$ & $\checkmark$ \\
MATH~\cite{hendrycks2021math} & test & 5,000 & $\checkmark$ & $\checkmark$ \\
C-Eval~\cite{huang2023ceval} & test & 12,342 & $\checkmark$ & -- \\
MMLU-Redux 2.0~\cite{gema2025mmluredux} & test & 5,431 & $\checkmark$ & -- \\
MMLU-Pro~\cite{wang2024mmlupro} & test & 12,032 & $\checkmark$ & $\checkmark$ \\
MMMU~\cite{yue2024mmmu} & validation & 900 & $\checkmark$ & $\checkmark$ \\
MathVision~\cite{wang2024mathvision} & testmini & 304 & $\checkmark$ & $\checkmark$ \\
MMBench (English)~\cite{liu2024mmbench} & dev & 4,329 & $\checkmark$ & $\checkmark$ \\
MMBench (Chinese)~\cite{liu2024mmbench} & dev & 4,329 & $\checkmark$ & $\checkmark$ \\
RealWorldQA~\cite{xai2024realworldqa} & test & 765 & $\checkmark$ & $\checkmark$ \\
\bottomrule
\end{tabularx}
\end{table}

%% file: tables/review_common.tex
\begin{table}[t]
\centering
\caption{Aligned comparison on 41,929 questions shared by all thirteen models. Micro weights questions equally; macro weights the ten source/language splits equally.}
\label{tab:common-source-results}
\scriptsize
\setlength{\tabcolsep}{2.5pt}
\begin{tabular*}{\columnwidth}{@{\extracolsep{\fill}}lrrr@{}}
\toprule
Model & Correct & Micro (\%) & Macro (\%) \\
\midrule
GPT-5.6-sol~\cite{openai2026gpt56sol} & 30,801 & 73.46 & 76.41 \\
GPT-6-sol~\cite{openai2026gpt6sol} & 30,260 & 72.17 & 72.84 \\
Claude-Sonnet-5~\cite{anthropic2026models} & 27,750 & 66.18 & 58.22 \\
Gemini-3.8-Flash~\cite{google2026gemini38flash} & 36,808 & 87.79 & 85.37 \\
Qwen3-VL-4B-Instruct~\cite{bai2025qwen3vl} & 17,842 & 42.55 & 42.45 \\
Qwen3-VL-8B~\cite{bai2025qwen3vl} & 20,105 & 47.95 & 48.61 \\
Qwen3.5-9B~\cite{qwen2026qwen35} & 26,892 & 64.14 & 69.27 \\
Qwen3.8-Max~\cite{qwen2026qwen38max} & 29,362 & 70.03 & 70.66 \\
InternVL3.5-8B~\cite{wang2025internvl35} & 22,640 & 54.00 & 49.67 \\
LLaVA-OneVision-1.5-8B~\cite{an2025llavaonevision15} & 13,718 & 32.72 & 34.14 \\
MiniCPM-V-2.6~\cite{yao2024minicpmv} & 12,549 & 29.93 & 30.12 \\
DeepSeek-V4.1-Flash~\cite{deepseekai2026deepseekv41flash} & 33,154 & 79.07 & 64.48 \\
GLM-5.3-Flash~\cite{glm5team2026glm5vibecodingagentic,zai2026glm53flash} & 20,979 & 50.03 & 52.22 \\
\bottomrule
\end{tabular*}
\end{table}

%% file: tables/question_text_access.tex
\begin{table}[t]
  \centering
  \caption{\textbf{Effect of question-text access.} Accuracy (\%) on the same 67,028 questions for each model, by capability and Overall. Image denotes the question image alone; With text additionally supplies the source question text. Bold marks the higher score within each model and column.}
  \label{tab:question-text-access}
  \fontsize{7}{8}\selectfont
  \setlength{\tabcolsep}{0.5pt}
  \renewcommand{\arraystretch}{1.08}
  \begin{tabularx}{\columnwidth}{@{}L{0.19\columnwidth}*{7}{Y}@{}}
    \toprule
    Input & GQA & M & NS & HSS & PA & GVU & Overall \\
    \midrule
    \multicolumn{8}{@{}l}{GPT-6-sol~\cite{openai2026gpt6sol}} \\
    Image & 41.93 & 81.12 & 78.44 & 75.97 & 76.94 & 78.46 & 72.91 \\
    With text & \textbf{70.79} & \textbf{94.39} & \textbf{92.67} & \textbf{92.12} & \textbf{90.73} & \textbf{91.73} & \textbf{89.04} \\
    \midrule
    \multicolumn{8}{@{}l}{InternVL3.5-8B~\cite{wang2025internvl35}} \\
    Image & 18.08 & 46.06 & 52.23 & 54.33 & 50.96 & 78.16 & 50.18 \\
    With text & \textbf{24.03} & \textbf{69.69} & \textbf{71.59} & \textbf{72.98} & \textbf{68.11} & \textbf{84.56} & \textbf{65.65} \\
    \midrule
    \multicolumn{8}{@{}l}{Qwen3-VL-8B~\cite{bai2025qwen3vl}} \\
    Image & 19.92 & 40.95 & 48.20 & 51.05 & 47.02 & 81.04 & 47.93 \\
    With text & \textbf{31.65} & \textbf{79.69} & \textbf{78.11} & \textbf{74.65} & \textbf{69.77} & \textbf{86.85} & \textbf{69.97} \\
    \bottomrule
  \end{tabularx}
\end{table}

%% file: tables/review_pairs.tex
\begin{table}[t]
\centering
\caption{Category denominators of the common layout evaluation set. All four models use the same questions and gold answers in both layouts.}
\label{tab:paired-cohorts}
\scriptsize
\setlength{\tabcolsep}{1.5pt}
\begin{tabularx}{\columnwidth}{@{}Xrrrrrr@{}}
\toprule
Model & GQA & M & NS & HSS & PA & Total \\
\midrule
Qwen3-VL-8B~\cite{bai2025qwen3vl} & 8,390 & 7,634 & 4,709 & 7,913 & 15,723 & 44,369 \\
InternVL3.5-8B~\cite{wang2025internvl35} & 8,390 & 7,634 & 4,709 & 7,913 & 15,723 & 44,369 \\
LLaVA-OV-1.5-8B~\cite{an2025llavaonevision15} & 8,390 & 7,634 & 4,709 & 7,913 & 15,723 & 44,369 \\
MiniCPM-V-2.6~\cite{yao2024minicpmv} & 8,390 & 7,634 & 4,709 & 7,913 & 15,723 & 44,369 \\
\bottomrule
\end{tabularx}
\end{table}

%% file: tables/method_comparison.tex
\begin{table}[t]
  \centering
  \caption{Accuracy (\%) on the 10,983-question ablation evaluation set, by language and capability. Chinese and English contain 2,423 and 8,560 questions, respectively. The teacher additionally receives the question text.}
  \label{tab:method-comparison}
  \scriptsize
  \setlength{\tabcolsep}{3pt}
  \begin{tabular*}{\columnwidth}{@{\extracolsep{\fill}}lrrr@{}}
    \toprule
    Subset & Base model & \methodname & Teacher \\
    \midrule
    \rastersubset{C} & \blankcell & 47.42 & \blankcell \\
    \rastersubset{E} & \blankcell & 44.42 & \blankcell \\
    \midrule
    \rastersubset{GQA} & 17.76 & 20.70 & 26.68 \\
    \rastersubset{M} & 42.46 & 47.19 & 54.20 \\
    \rastersubset{NS} & 37.72 & 39.13 & 58.66 \\
    \rastersubset{HSS} & 42.95 & 49.49 & 68.16 \\
    \rastersubset{PA} & 38.79 & 44.11 & 59.78 \\
    \rastersubset{GVU} & 51.39 & 74.62 & 73.88 \\
    \bottomrule
  \end{tabular*}
\end{table}

%% file: tables/attention_latent_region_heads.tex
\begin{table}[t]
  \centering
  \caption{\textbf{Region-specialized heads for all latent tokens.} For each latent and target region, the head with the largest area-weighted regional attention mass is selected across all 36 layers and 32 heads. Layer and head indices are one-based; mass is a percentage of full-context attention. The $z_1$ and $z_8$ rows reproduce Fig.~\ref{fig:attention-case}(a).}
  \label{tab:latent-region-heads}
  \small
  \setlength{\tabcolsep}{4pt}
  \begin{tabular}{@{}llrrr@{}}
    \toprule
    Latent & Target region & Layer & Head & Mass (\%) \\
    \midrule
    \rowcolor{black!6}
    $z_1$ & Question text & 18 & 29 & 28.64 \\
    \rowcolor{black!6}
    $z_1$ & Diagram & 8 & 22 & 20.09 \\
    $z_2$ & Question text & 18 & 26 & 37.23 \\
    $z_2$ & Diagram & 14 & 9 & 45.33 \\
    \rowcolor{black!6}
    $z_3$ & Question text & 18 & 26 & 27.63 \\
    \rowcolor{black!6}
    $z_3$ & Diagram & 14 & 9 & 86.41 \\
    $z_4$ & Question text & 14 & 32 & 20.87 \\
    $z_4$ & Diagram & 14 & 9 & 72.81 \\
    \rowcolor{black!6}
    $z_5$ & Question text & 8 & 23 & 26.92 \\
    \rowcolor{black!6}
    $z_5$ & Diagram & 14 & 9 & 29.97 \\
    $z_6$ & Question text & 7 & 25 & 20.43 \\
    $z_6$ & Diagram & 4 & 19 & 22.68 \\
    \rowcolor{black!6}
    $z_7$ & Question text & 7 & 25 & 19.82 \\
    \rowcolor{black!6}
    $z_7$ & Diagram & 7 & 5 & 20.83 \\
    $z_8$ & Question text & 2 & 13 & 23.83 \\
    $z_8$ & Diagram & 2 & 24 & 28.60 \\
    \bottomrule
  \end{tabular}
\end{table}

%% file: tables/attention_regions.tex
\begin{table}[t]
  \centering
  \caption{\textbf{Regional visual attention.} Mass (\%), averaged over layers 1--9, all 32 heads, and eight queries per group. Text and diagram use the masks in Fig.~\ref{fig:attention-case}(a), weighted by their area within each patch; Background is their complement. Regions sum to Page. Probabilities retain full-context normalization.}
  \label{tab:attention-regions}
  \scriptsize
  \setlength{\tabcolsep}{2.5pt}
  \begin{tabularx}{\linewidth}{@{}l*{4}{Y}@{}}
    \toprule
    Query group & \makecell{Question\\text} & Diagram & \makecell{Back-\\ground} & Page \\
    \midrule
    Base answer & 0.75 & 0.40 & 5.16 & 6.31 \\
    MP-OPD latent & \textbf{2.27} & \textbf{1.80} & \textbf{26.91} & \textbf{30.97} \\
    MP-OPD answer & 0.82 & 0.40 & 5.32 & 6.54 \\
    \bottomrule
  \end{tabularx}
\end{table}

%% file: tables/attention_head_rankings.tex
\begin{table}[t]
  \centering
  \caption{\textbf{Head identities for latent access.} The three heads with the largest attention mass to the eight latent tokens at each prediction position shown in Fig.~\ref{fig:attention-case}(c). Each entry gives the one-based layer/head indices and attention mass (\%). Heads are ranked across all 36 layers and 32 heads; probabilities remain normalized over the complete context.}
  \label{tab:attention-head-rankings}
  \small
  \setlength{\tabcolsep}{5pt}
  \begin{tabular}{@{}rlccc@{}}
    \toprule
    Position & Output & Top 1 & Top 2 & Top 3 \\
    \midrule\addlinespace[4pt]
    1 & \texttt{We} & \makecell{L20/H21\\52.93\%} & \makecell{L29/H31\\49.02\%} & \makecell{L6/H9\\40.80\%} \\\addlinespace[11pt]
    2 & \texttt{are} & \makecell{L6/H9\\17.53\%} & \makecell{L34/H28\\14.85\%} & \makecell{L28/H15\\11.81\%} \\\addlinespace[11pt]
    3 & \texttt{given} & \makecell{L6/H9\\17.46\%} & \makecell{L1/H1\\6.08\%} & \makecell{L2/H26\\5.85\%} \\\addlinespace[11pt]
    4 & \texttt{triangle} & \makecell{L6/H9\\17.41\%} & \makecell{L6/H10\\5.66\%} & \makecell{L1/H1\\5.47\%} \\\addlinespace[11pt]
    5 & \texttt{\$} & \makecell{L6/H9\\8.53\%} & \makecell{L6/H10\\7.15\%} & \makecell{L2/H21\\5.74\%} \\\addlinespace[11pt]
    6 & \texttt{ABC} & \makecell{L2/H10\\14.66\%} & \makecell{L2/H7\\6.71\%} & \makecell{L6/H10\\6.61\%} \\\addlinespace[11pt]
    7 & \texttt{\$} & \makecell{L6/H9\\12.55\%} & \makecell{L1/H17\\6.87\%} & \makecell{L6/H10\\6.37\%} \\\addlinespace[11pt]
    8 & \texttt{with} & \makecell{L2/H7\\5.13\%} & \makecell{L33/H22\\4.94\%} & \makecell{L2/H10\\4.86\%} \\
    \addlinespace[3pt]\midrule\addlinespace[3pt]
    1207 & \texttt{adr} & \makecell{L1/H21\\99.17\%} & \makecell{L1/H24\\36.69\%} & \makecell{L1/H22\\31.70\%} \\
    \addlinespace[4pt]\bottomrule
  \end{tabular}\par\vspace{6pt}
\end{table}

%% file: main.bbl
\begin{thebibliography}{53}
\providecommand{\natexlab}[1]{#1}
\providecommand{\url}[1]{\texttt{#1}}
\expandafter\ifx\csname urlstyle\endcsname\relax
  \providecommand{\doi}[1]{doi: #1}\else
  \providecommand{\doi}{doi: \begingroup \urlstyle{rm}\Url}\fi

\bibitem[Agarwal et~al.(2024)Agarwal, Vieillard, Zhou, Stanczyk, Ramos, Geist,
  and Bachem]{agarwal2024gkd}
Rishabh Agarwal, Nino Vieillard, Yongchao Zhou, Piotr Stanczyk, Sabela Ramos,
  Matthieu Geist, and Olivier Bachem.
\newblock On-policy distillation of language models: Learning from
  self-generated mistakes.
\newblock In \emph{ICLR}, 2024.

\bibitem[An et~al.(2025)An, Xie, Yang, Zhang, Zhao, Cheng, Wang, Xu, Chen, Zhu,
  et~al.]{an2025llavaonevision15}
Xiang An, Yin Xie, Kaicheng Yang, Wenkang Zhang, Xiuwei Zhao, Zheng Cheng,
  Yirui Wang, Songcen Xu, Changrui Chen, Didi Zhu, and others.
\newblock {LLaVA-OneVision-1.5}: Fully open framework for democratized
  multimodal training.
\newblock \emph{arXiv preprint arXiv:2509.23661}, 2025.

\bibitem[{Anthropic}(2026)]{anthropic2026models}
{Anthropic}.
\newblock Models overview.
\newblock Claude Platform documentation, 2026.

\bibitem[Bai et~al.(2025)Bai, Cai, Chen, Chen, Chen, Cheng, Deng, Ding, Gao,
  Ge, et~al.]{bai2025qwen3vl}
Shuai Bai, Yuxuan Cai, Ruizhe Chen, Keqin Chen, Xionghui Chen, Zesen Cheng,
  Lianghao Deng, Wei Ding, Chang Gao, Chunjiang Ge, and others.
\newblock {Qwen3-VL} technical report.
\newblock \emph{arXiv preprint arXiv:2511.21631}, 2025.

\bibitem[Choi et~al.(2026)Choi, Zhao, Appalla, Mukesh, Vasani, and
  Qian]{choi2026ippg}
Joong~Ho Choi, Jiayang Zhao, Avani Appalla, Himansh Mukesh, Dhwanil Vasani, and
  Boyi Qian.
\newblock Token-efficient multimodal reasoning via image prompt packaging.
\newblock \emph{arXiv preprint arXiv:2604.02492}, 2026.

\bibitem[Clark et~al.(2018)Clark, Cowhey, Etzioni, Khot, Sabharwal, Schoenick,
  and Tafjord]{clark2018arc}
Peter Clark, Isaac Cowhey, Oren Etzioni, Tushar Khot, Ashish Sabharwal, Carissa
  Schoenick, and Oyvind Tafjord.
\newblock Think you have solved question answering? try {ARC}, the {AI2}
  reasoning challenge.
\newblock \emph{arXiv preprint arXiv:1803.05457}, 2018.

\bibitem[{DeepSeek-AI}(2026)]{deepseekai2026deepseekv41flash}
{DeepSeek-AI}.
\newblock {DeepSeek-V4.1-Flash}: Pushing the limits of {KV} cache compression.
\newblock Hugging Face model card, 2026.

\bibitem[Gema et~al.(2025)Gema, Leang, Hong, Devoto, Mancino, Saxena, He, Zhao,
  Du, Madani, et~al.]{gema2025mmluredux}
Aryo~Pradipta Gema, Joshua Ong~Jun Leang, Giwon Hong, Alessio Devoto, Alberto
  Carlo~Maria Mancino, Rohit Saxena, Xuanli He, Yu Zhao, Xiaotang Du, Mohammad
  Reza~Ghasemi Madani, and others.
\newblock Are we done with {MMLU}?
\newblock In \emph{NAACL}, 2025.

\bibitem[{GLM-5 Team}(2026)]{glm5team2026glm5vibecodingagentic}
{GLM-5 Team}.
\newblock {GLM-5}: From vibe coding to agentic engineering.
\newblock arXiv preprint arXiv:2602.15763, 2026.

\bibitem[{Google}(2026)]{google2026gemini38flash}
{Google}.
\newblock {Gemini 3.8 Flash}.
\newblock Google AI Studio model documentation, 2026.

\bibitem[Gu et~al.(2024)Gu, Dong, Wei, and Huang]{gu2024minillm}
Yuxian Gu, Li Dong, Furu Wei, and Minlie Huang.
\newblock {MiniLLM}: Knowledge distillation of large language models.
\newblock In \emph{ICLR}, 2024.

\bibitem[Hao et~al.(2025)Hao, Sukhbaatar, Su, Li, Hu, Weston, and
  Tian]{hao2025coconut}
Shibo Hao, Sainbayar Sukhbaatar, DiJia Su, Xian Li, Zhiting Hu, Jason Weston,
  and Yuandong Tian.
\newblock Training large language models to reason in a continuous latent
  space.
\newblock In \emph{COLM}, 2025.

\bibitem[He et~al.(2024)He, Li, Liu, Tan, Wang, Huang, Bu, Guo, Hu, Zheng,
  et~al.]{he2024chinese}
Yancheng He, Shilong Li, Jiaheng Liu, Yingshui Tan, Weixun Wang, Hui Huang,
  Xingyuan Bu, Hangyu Guo, Chengwei Hu, Boren Zheng, and others.
\newblock Chinese {SimpleQA}: A chinese factuality evaluation for large
  language models.
\newblock \emph{arXiv preprint arXiv:2411.07140}, 2024.

\bibitem[Hendrycks et~al.(2021{\natexlab{a}})Hendrycks, Burns, Basart, Zou,
  Mazeika, Song, and Steinhardt]{hendrycks2021mmlu}
Dan Hendrycks, Collin Burns, Steven Basart, Andy Zou, Mantas Mazeika, Dawn
  Song, and Jacob Steinhardt.
\newblock Measuring massive multitask language understanding.
\newblock In \emph{ICLR}, 2021{\natexlab{a}}.

\bibitem[Hendrycks et~al.(2021{\natexlab{b}})Hendrycks, Burns, Kadavath, Arora,
  Basart, Tang, Song, and Steinhardt]{hendrycks2021math}
Dan Hendrycks, Collin Burns, Saurav Kadavath, Akul Arora, Steven Basart, Eric
  Tang, Dawn Song, and Jacob Steinhardt.
\newblock Measuring mathematical problem solving with the {MATH} dataset.
\newblock In \emph{NeurIPS}, 2021{\natexlab{b}}.

\bibitem[Hu et~al.(2022)Hu, Shen, Wallis, Allen-Zhu, Li, Wang, Wang, and
  Chen]{hu2022lora}
Edward~J. Hu, Yelong Shen, Phillip Wallis, Zeyuan Allen-Zhu, Yuanzhi Li, Shean
  Wang, Lu Wang, and Weizhu Chen.
\newblock {LoRA}: Low-rank adaptation of large language models.
\newblock In \emph{ICLR}, 2022.

\bibitem[Huang et~al.(2024)Huang, Dong, Zhang, Wang, He, Wang, Lin, Zhang, and
  Yu]{huang2024opera}
Qidong Huang, Xiaoyi Dong, Pan Zhang, Bin Wang, Conghui He, Jiaqi Wang, Dahua
  Lin, Weiming Zhang, and Nenghai Yu.
\newblock {OPERA}: Alleviating hallucination in multi-modal large language
  models via over-trust penalty and retrospection-allocation.
\newblock In \emph{CVPR}, pages 13418--13427, 2024.

\bibitem[Huang et~al.(2023)Huang, Bai, Zhu, Zhang, Zhang, Su, Liu, Lv, Zhang,
  Lei, et~al.]{huang2023ceval}
Yuzhen Huang, Yuzhuo Bai, Zhihao Zhu, Junlei Zhang, Jinghan Zhang, Tangjun Su,
  Junteng Liu, Chuancheng Lv, Yikai Zhang, Jiayi Lei, and others.
\newblock {C-Eval}: A multi-level multi-discipline chinese evaluation suite for
  foundation models.
\newblock In \emph{NeurIPS}, 2023.

\bibitem[Kim et~al.(2022)Kim, Hong, Yim, Nam, Park, Yim, Hwang, Yun, Han, and
  Park]{kim2022donut}
Geewook Kim, Teakgyu Hong, Moonbin Yim, Jeongyeon Nam, Jinyoung Park, Jinyeong
  Yim, Wonseok Hwang, Sangdoo Yun, Dongyoon Han, and Seunghyun Park.
\newblock {OCR}-free document understanding transformer.
\newblock In \emph{ECCV}, 2022.

\bibitem[Lai et~al.(2017)Lai, Xie, Liu, Yang, and Hovy]{lai2017race}
Guokun Lai, Qizhe Xie, Hanxiao Liu, Yiming Yang, and Eduard Hovy.
\newblock {RACE}: Large-scale {ReAding} comprehension dataset from
  examinations.
\newblock In \emph{EMNLP}, 2017.

\bibitem[Lee et~al.(2023)Lee, Joshi, Turc, Hu, Liu, Eisenschlos, Khandelwal,
  Shaw, Chang, and Toutanova]{lee2023pix2struct}
Kenton Lee, Mandar Joshi, Iulia Turc, Hexiang Hu, Fangyu Liu, Julian
  Eisenschlos, Urvashi Khandelwal, Peter Shaw, Ming-Wei Chang, and Kristina
  Toutanova.
\newblock {Pix2Struct}: Screenshot parsing as pretraining for visual language
  understanding.
\newblock In \emph{ICML}, 2023.

\bibitem[Liang et~al.(2026)Liang, Zheng, Wang, and Mao]{liang2026spiral}
Tianyu Liang, Xiangxi Zheng, Yilin Wang, and Dongxing Mao.
\newblock Same semantics, different paths: Self-improving alignment for
  vision-text compression.
\newblock \emph{arXiv preprint arXiv:2608.02109}, 2026.

\bibitem[Liu et~al.(2024)Liu, Duan, Zhang, Li, Zhang, Zhao, Yuan, Wang, He,
  Liu, et~al.]{liu2024mmbench}
Yuan Liu, Haodong Duan, Yuanhan Zhang, Bo Li, Songyang Zhang, Wangbo Zhao, Yike
  Yuan, Jiaqi Wang, Conghui He, Ziwei Liu, and others.
\newblock {MMBench}: Is your multi-modal model an all-around player?
\newblock In \emph{ECCV}, 2024.

\bibitem[Lyu et~al.(2025)Lyu, Ma, and Chen]{lyu2025pixelworld}
Zhiheng Lyu, Xueguang Ma, and Wenhu Chen.
\newblock {PixelWorld}: How far are we from perceiving everything as pixels?
\newblock \emph{arXiv preprint arXiv:2501.19339}, 2025.

\bibitem[Masry et~al.(2022)Masry, Long, Tan, Joty, and Hoque]{masry2022chartqa}
Ahmed Masry, Do~Xuan Long, Jia~Qing Tan, Shafiq Joty, and Enamul Hoque.
\newblock {ChartQA}: A benchmark for question answering about charts with
  visual and logical reasoning.
\newblock In \emph{Findings of ACL}, 2022.

\bibitem[Mathew et~al.(2021)Mathew, Karatzas, and Jawahar]{mathew2021docvqa}
Minesh Mathew, Dimosthenis Karatzas, and C.~V. Jawahar.
\newblock {DocVQA}: A dataset for {VQA} on document images.
\newblock In \emph{WACV}, 2021.

\bibitem[{Maxwell-Jia}(2024)]{maxwelljia2024aime}
{Maxwell-Jia}.
\newblock {AIME 2024 Dataset}.
\newblock Hugging Face distribution of AIME 2024 I and II, 2024.
\newblock Accessed 2026-11-02.

\bibitem[Mihaylov et~al.(2018)Mihaylov, Clark, Khot, and
  Sabharwal]{mihaylov2018openbookqa}
Todor Mihaylov, Peter Clark, Tushar Khot, and Ashish Sabharwal.
\newblock Can a suit of armor conduct electricity? a new dataset for open book
  question answering.
\newblock In \emph{EMNLP}, 2018.

\bibitem[{OpenAI}(2026{\natexlab{a}})]{openai2026codex}
{OpenAI}.
\newblock {Codex}.
\newblock Official code repository, 2026{\natexlab{a}}.

\bibitem[{OpenAI}(2026{\natexlab{b}})]{openai2026gpt56sol}
{OpenAI}.
\newblock {GPT-5.6 Sol Model}.
\newblock OpenAI API documentation, 2026{\natexlab{b}}.

\bibitem[{OpenAI}(2026{\natexlab{c}})]{openai2026gpt6sol}
{OpenAI}.
\newblock {GPT-6 Sol Model}.
\newblock OpenAI API documentation, 2026{\natexlab{c}}.
\newblock Accessed 2026-10-15.

\bibitem[{OpenAI}(2026{\natexlab{d}})]{openai2026models}
{OpenAI}.
\newblock Models.
\newblock OpenAI API documentation, 2026{\natexlab{d}}.

\bibitem[{Qwen Team}(2026{\natexlab{a}})]{qwen2026qwen35}
{Qwen Team}.
\newblock {Qwen3.5}: Towards native multimodal agents, 2026{\natexlab{a}}.

\bibitem[{Qwen Team}(2026{\natexlab{b}})]{qwen2026qwen38max}
{Qwen Team}.
\newblock {Qwen3.8-Max}: A new bar for coding and cowork, 2026{\natexlab{b}}.

\bibitem[Rein et~al.(2023)Rein, Hou, Stickland, Petty, Pang, Dirani, Michael,
  and Bowman]{rein2023gpqa}
David Rein, Betty~Li Hou, Asa~Cooper Stickland, Jackson Petty, Richard~Yuanzhe
  Pang, Julien Dirani, Julian Michael, and Samuel~R. Bowman.
\newblock {GPQA}: A graduate-level google-proof {Q\&A} benchmark.
\newblock \emph{arXiv preprint arXiv:2311.12022}, 2023.

\bibitem[Richardson et~al.(2013)Richardson, Burges, and
  Renshaw]{richardson2013mctest}
Matthew Richardson, Christopher J.~C. Burges, and Erin Renshaw.
\newblock {MCTest}: A challenge dataset for the open-domain machine
  comprehension of text.
\newblock In \emph{EMNLP}, 2013.

\bibitem[Rust et~al.(2023)Rust, Lotz, Bugliarello, Salesky, de~Lhoneux, and
  Elliott]{rust2023pixel}
Phillip Rust, Jonas~F. Lotz, Emanuele Bugliarello, Elizabeth Salesky, Miryam de
  Lhoneux, and Desmond Elliott.
\newblock Language modelling with pixels.
\newblock In \emph{ICLR}, 2023.

\bibitem[Shen et~al.(2025)Shen, Yan, Zhang, Hu, Du, and He]{shen2025codi}
Zhenyi Shen, Hanqi Yan, Linhai Zhang, Zhanghao Hu, Yali Du, and Yulan He.
\newblock {CODI}: Compressing chain-of-thought into continuous space via
  self-distillation.
\newblock In \emph{EMNLP}, 2025.

\bibitem[Sheng et~al.(2024)Sheng, Zhang, Ye, Wu, Zhang, Zhang, Peng, Lin, and
  Wu]{sheng2024hybridflow}
Guangming Sheng, Chi Zhang, Zilingfeng Ye, Xibin Wu, Wang Zhang, Ru Zhang,
  Yanghua Peng, Haibin Lin, and Chuan Wu.
\newblock {HybridFlow}: A flexible and efficient {RLHF} framework.
\newblock \emph{arXiv preprint arXiv:2409.19256}, 2024.

\bibitem[Singh et~al.(2019)Singh, Natarajan, Shah, Jiang, Chen, Batra, Parikh,
  and Rohrbach]{singh2019textvqa}
Amanpreet Singh, Vivek Natarajan, Meet Shah, Yu Jiang, Xinlei Chen, Dhruv
  Batra, Devi Parikh, and Marcus Rohrbach.
\newblock Towards {VQA} models that can read.
\newblock In \emph{CVPR}, 2019.

\bibitem[Sun et~al.(2026)Sun, Yuan, Liu, Zhao, Zhang, Dredze, and
  Bai]{sun2026readingnotthinking}
Kaiser Sun, Xiaochuang Yuan, Hongjun Liu, Chen Zhao, Cheng Zhang, Mark Dredze,
  and Fan Bai.
\newblock Reading, not thinking: Understanding and bridging the modality gap
  when text becomes pixels in multimodal {LLM}s.
\newblock \emph{arXiv preprint arXiv:2603.09095}, 2026.

\bibitem[van Sprang et~al.(2026)van Sprang, Samson, Lucic, Acar, Ghebreab, and
  Asano]{vansprang2026rest}
Angela van Sprang, Laurens Samson, Ana Lucic, Erman Acar, Sennay Ghebreab, and
  Yuki~M. Asano.
\newblock Same content, different answers: Cross-modal inconsistency in
  {MLLM}s.
\newblock \emph{arXiv preprint arXiv:2512.08923}, 2026.

\bibitem[Vapnik and Vashist(2009)]{vapnik2009lupi}
Vladimir Vapnik and Akshay Vashist.
\newblock A new learning paradigm: Learning using privileged information.
\newblock \emph{Neural Netw.}, 22\penalty0 (5--6):\penalty0 544--557, 2009.

\bibitem[Wang et~al.(2024{\natexlab{a}})Wang, Pan, Shi, Lu, Zhan, and
  Li]{wang2024mathvision}
Ke Wang, Junting Pan, Weikang Shi, Zimu Lu, Mingjie Zhan, and Hongsheng Li.
\newblock Measuring multimodal mathematical reasoning with {MATH-Vision}
  dataset.
\newblock \emph{arXiv preprint arXiv:2402.14804}, 2024{\natexlab{a}}.

\bibitem[Wang et~al.(2025)Wang, Gao, Gu, Pu, Cui, Wei, Liu, Jing, Ye, Shao,
  et~al.]{wang2025internvl35}
Weiyun Wang, Zhangwei Gao, Lixin Gu, Hengjun Pu, Long Cui, Xingguang Wei,
  Zhaoyang Liu, Linglin Jing, Shenglong Ye, Jie Shao, and others.
\newblock {InternVL3.5}: Advancing open-source multimodal models in
  versatility, reasoning, and efficiency.
\newblock \emph{arXiv preprint arXiv:2508.18265}, 2025.

\bibitem[Wang et~al.(2024{\natexlab{b}})Wang, Ma, Zhang, Ni, Chandra, Guo, Ren,
  Arulraj, He, Jiang, et~al.]{wang2024mmlupro}
Yubo Wang, Xueguang Ma, Ge Zhang, Yuansheng Ni, Abhranil Chandra, Shiguang Guo,
  Weiming Ren, Aaran Arulraj, Xuan He, Ziyan Jiang, and others.
\newblock {MMLU-Pro}: A more robust and challenging multi-task language
  understanding benchmark.
\newblock In \emph{NeurIPS}, 2024{\natexlab{b}}.

\bibitem[Wei et~al.(2024)Wei, Nguyen, Chung, Jiao, Papay, Glaese, Schulman, and
  Fedus]{wei2024simpleqa}
Jason Wei, Karina Nguyen, Hyung~Won Chung, Yunxin~Joy Jiao, Spencer Papay,
  Amelia Glaese, John Schulman, and William Fedus.
\newblock Measuring short-form factuality in large language models.
\newblock \emph{arXiv preprint arXiv:2411.04368}, 2024.

\bibitem[Wu et~al.(2025)Wu, Wang, Xiao, Peng, and Fu]{wu2025retrieval}
Wenhao Wu, Yizhong Wang, Guangxuan Xiao, Hao Peng, and Yao Fu.
\newblock Retrieval head mechanistically explains long-context factuality.
\newblock In \emph{ICLR}, 2025.

\bibitem[{xAI}(2024)]{xai2024realworldqa}
{xAI}.
\newblock {RealWorldQA}.
\newblock Hugging Face dataset, 2024.
\newblock Accessed 2026-09-23.

\bibitem[Xiao et~al.(2024)Xiao, Tian, Chen, Han, and
  Lewis]{xiao2024streamingllm}
Guangxuan Xiao, Yuandong Tian, Beidi Chen, Song Han, and Mike Lewis.
\newblock Efficient streaming language models with attention sinks.
\newblock In \emph{ICLR}, 2024.

\bibitem[Yao et~al.(2024)Yao, Yu, Zhang, Wang, Cui, Zhu, Cai, Li, Zhao, He,
  et~al.]{yao2024minicpmv}
Yuan Yao, Tianyu Yu, Ao Zhang, Chongyi Wang, Junbo Cui, Hongji Zhu, Tianchi
  Cai, Haoyu Li, Weilin Zhao, Zhihui He, and others.
\newblock {MiniCPM-V}: A {GPT-4V} level {MLLM} on your phone.
\newblock \emph{arXiv preprint arXiv:2408.01800}, 2024.

\bibitem[Yue et~al.(2024)Yue, Ni, Zheng, Zhang, Liu, Zhang, Stevens, Jiang,
  Ren, Sun, et~al.]{yue2024mmmu}
Xiang Yue, Yuansheng Ni, Tianyu Zheng, Kai Zhang, Ruoqi Liu, Ge Zhang, Samuel
  Stevens, Dongfu Jiang, Weiming Ren, Yuxuan Sun, and others.
\newblock {MMMU}: A massive multi-discipline multimodal understanding and
  reasoning benchmark for expert {AGI}.
\newblock In \emph{CVPR}, 2024.

\bibitem[{Z.ai}(2026)]{zai2026glm53flash}
{Z.ai}.
\newblock {GLM-5.3-Flash/FlashX}: Overview.
\newblock Official model documentation, 2026.

\end{thebibliography}
